\documentclass[11pt]{article}

\usepackage[margin=1in]{geometry}

\usepackage[numbers,sort&compress]{natbib}

\usepackage{url}
\usepackage{booktabs}
\usepackage{amsmath,amssymb,amsthm}
\usepackage{mathtools}
\usepackage{bm}
\usepackage{xcolor}
\usepackage{array}
\usepackage{graphicx}
\usepackage{enumitem}
\usepackage{tikz}
\usepackage{subcaption}
\usepackage{siunitx}
\usepackage{multirow}
\usepackage{comment}
\usepackage[hidelinks]{hyperref}
\hypersetup{
  pdftitle={Simplicial Language Models},
  pdfauthor={Layal Bou Hamdan, Gunnar E. Carlsson, Vasileios Maroulas}
}

\usetikzlibrary{arrows.meta,backgrounds,fit,positioning,calc}

\colorlet{cWalk}  {gray!13}
\colorlet{cEmbed} {teal!22}
\colorlet{cEnc}   {blue!18}
\colorlet{cCtx}   {violet!15}
\colorlet{cScore} {blue!9}
\colorlet{cLoss}  {orange!28}
\colorlet{cRouter}{green!18!teal!30}
\colorlet{cAR}    {red!12}
\colorlet{cMask}  {red!15}

\tikzset{
  fbox/.style={
    draw,
    thick,
    rounded corners=4pt,
    minimum width=7.6cm,
    align=center,
    inner xsep=8pt,
    inner ysep=5pt
  },
  tok/.style={
    draw,
    thick,
    rounded corners=3pt,
    minimum width=0.88cm,
    minimum height=0.56cm,
    align=center,
    font=\footnotesize
  },
  masktok/.style={
    tok,
    fill=cMask
  },
  ann/.style={
    draw=gray!50,
    fill=white,
    rounded corners=2pt,
    font=\scriptsize,
    align=left,
    inner sep=4pt
  },
  arr/.style={
    ->,
    thick,
    >=Stealth
  },
  darr/.style={
    ->,
    gray,
    dashed,
    thin,
    >=Stealth
  }
}

\newcommand{\R}{\mathbb{R}}
\newcommand{\diag}{\operatorname{diag}}

\newcommand{\im}{\operatorname{im}}
\newcommand{\supp}{\operatorname{supp}}

\newcommand{\best}[1]{%
  \ensuremath{\textcolor{orange!68!black}{\pmb{#1}}}%
}

\newcommand{\second}[1]{%
  \ensuremath{\textcolor{blue}{#1}}%
}

\newcommand{\res}[2]{%
  \ensuremath{%
    \num[round-mode=places,round-precision=4]{#1}
    \pm
    \num[round-mode=places,round-precision=4]{#2}%
  }%
}

\newtheorem{theorem}{Theorem}
\newtheorem{proposition}{Proposition}

\theoremstyle{definition}

\theoremstyle{remark}
\newtheorem{remark}{Remark}

\newtheorem*{theorem*}{Theorem}
\newtheorem*{lemma*}{Lemma}
\newtheorem*{proposition*}{Proposition}
\newtheorem*{corollary*}{Corollary}

\title{Simplicial Language Models}

\author{
Layal Bou Hamdan\\
Department of Mathematics\\
University of Tennessee\\
Knoxville, TN, USA\\
\texttt{lbouhamd@vols.utk.edu}
\and
Gunnar E. Carlsson\\
Department of Mathematics, Stanford University\\
BluelightAI Inc.\\
Stanford, CA, USA\\
\texttt{carlsson@stanford.edu}
\and
Vasileios Maroulas\\
Department of Mathematics\\
University of Tennessee\\
Knoxville, TN, USA\\
\texttt{vasileios.maroulas@utk.edu}
}

\date{}

\begin{document}

\maketitle

\begin{abstract}
Many real-world systems involve multiway interactions that cannot be fully captured by pairwise graph representations. We introduce a Hodge-structured framework for sequence modeling on simplicial complexes that represents simplices across dimensions as discrete tokens and explicitly incorporates orientation, dimension, and boundary structure into their representations. To generate topology-aware sequences, we construct a local Markov walk from the weighted Hodge \(k\)-Laplacian. Because the Hodge Laplacian contains signed, orientation-dependent interactions, we lift the process to a doubled orientation space and derive a nonnegative, column-stochastic Markov kernel whose antisymmetric component recovers the signed Hodge operator. We model the resulting simplex trajectories with a transformer to learn contextual representations and support autoregressive next-simplex prediction. We further show that representations restricted to incidence information up to the current simplex dimension can lose predictive information contained in higher-dimensional cofaces, yielding a strict Bayes-optimal log-loss gap for next-simplex prediction. Empirically, the proposed framework achieves competitive or improved performance across link prediction, node classification, and autoregressive next-simplex prediction on ten datasets spanning both graph-derived simplicial complexes and datasets with directly observed higher-order interactions. These results demonstrate that explicitly coupling Hodge-theoretic structure with transformer-based sequence modeling provides a principled approach to both representation learning and autoregressive modeling on higher-order relational data.

\end{abstract}

\section{Introduction}

Sequence modeling provides a flexible framework for learning from discrete and structured data \cite{vaswani2017attention,Bommasani2021FoundationModels}, with transformers achieving remarkable success in natural language \cite{brown2020language}, code \cite{Chen2021EvaluatingLL}, images \cite{ramesh2021zero}, and other structured symbolic domains such as molecular strings and reactions \cite{schwaller2019molecular,Vogiatzis2025design}. Although a growing line of work extends this paradigm to graph-structured data \cite{kong2025gofa,majee2025tabglm,tang2024higpt,tang2024graphgpt,ye2024language,wang2023docgraphlm,liu2024one}, many real-world systems are not fundamentally pairwise. Social groups, co-authorship cliques, multi-agent interactions, molecular motifs, and higher-order scientific relationships all involve simultaneous interactions among sets of entities that cannot be reduced to nodes and their pairwise connections  \cite{battiston2020networks,feng2019hypergraph,bodnar2021weisfeiler}.

These higher-order relationships are relevant to practical search, recommendation, and prediction tasks. For example, in scientific collaboration networks, representing groups of coauthors may help identify potential collaborators whose relationships are not fully captured by pairwise connections. In e-commerce, capturing relationships among groups of products could support the discovery of related items and the recommendation of complementary products. Similarly, in webpage networks, higher-order connectivity may provide useful structural information for identifying related pages or predicting missing links, while in social contact networks, simultaneous interactions among multiple individuals can reveal patterns of group behavior. Such applications motivate the study of higher-order relational representations and prediction methods
\cite{battiston2020networks,benson2018simplicial,piaggesi2022effective}.

Simplicial complexes provide a natural representation for such data by encoding higher-order interactions, incidence relations, and orientation structure within a single combinatorial object \cite{papamarkou2024positiontopologicaldeeplearning,zhe2025topological,mitchell2024atopological}. However, existing sequence-based methods for graphs and higher-order networks typically use walks or tokenizations whose topology is implicit in the data-generation procedure, rather than explicitly represented in the sequence model \cite{grover2016node2vec,billings2019simplex2vec,piaggesi2022effective}. To our knowledge, no prior work has formulated language modeling directly over simplex-token sequences with a shared vocabulary spanning multiple simplex dimensions.

We develop the Simplicial Language Model (SLM), a framework for self-supervised sequence modeling on simplicial complexes. Here, language modeling refers to modeling discrete sequences of simplices as tokens rather than natural-language text. SLM trains transformer models on simplex sequences generated by topology-aware walks, supporting both representation learning and autoregressive prediction. A key technical component is a walk construction on oriented simplices that converts signed weighted Hodge-Laplacian interactions into stochastic transitions on a lifted orientation space. We also show that modeling simplices directly can avoid information loss caused by reducing higher-order structure to lower-dimensional faces such as nodes and edges.

Despite using only structural inputs, SLM performs strongly on discriminative and autoregressive tasks across homophilic and heterophilic datasets. Homophilic datasets are those in which connected nodes or adjacent simplices tend to share labels or attributes, whereas heterophilic datasets exhibit the opposite pattern \cite{bodnar2023neural}. SLM performs competitively across graph-derived and observed higher-order datasets. We make the following contributions:
\begin{enumerate}
    \item We introduce SLM, a transformer-based framework that treats simplices across dimensions as discrete tokens for self-supervised sequence modeling.
    \item We construct a local nonnegative stochastic walk kernel on oriented simplices induced by the weighted Hodge $k$-Laplacian that satisfies the required lift constraint. Theorem~\ref{thm:main} establishes the validity of the construction.
\item Proposition~\ref{prop:main-bayes} shows that representations restricted to information up to the current simplex dimension can lose predictive information encoded in upper incidences. This identifies a fundamental representation bottleneck for reductions that ignore the higher-dimensional simplices containing the current simplex.
    \item We evaluate SLM on link prediction, node classification, and autoregressive next-simplex prediction, showing competitive or stronger performance than baseline sequence and representation methods.
\end{enumerate}
\section{Related Work}
A substantial body of work studies stochastic processes on simplicial complexes as higher-order analogs of graph diffusion. Parzanchevski and Rosenthal \cite{parzanchevski2017simplicial} introduced high-dimensional random walks on oriented simplices induced by shared cofaces, showing that return probabilities and recurrence-transience behavior are governed by the spectral properties of the upper Hodge Laplacian, with the walk detecting nontrivial homology. Mukherjee and Steenbergen \cite{mukherjee2016random} complemented this by defining upper- and lower-adjacent walks with absorbing states, relating their stationary distributions to the corresponding components of the Hodge Laplacian, and applying the lower walk to label propagation on oriented edges. Schaub et al.~\cite{schaub2020random} developed a lifted random walk on the edge space, showing that edge-space diffusion and PageRank-like constructions arise naturally from topological operators. Their construction focuses on the Hodge \(1\)-Laplacian, the case \(k=1\) in the Hodge \(k\)-Laplacian family, and introduces an explicit laziness term to ensure nonnegative transition probabilities. Our paper contributes to this line of work by developing a local, nonnegative, column-stochastic transition kernel on oriented simplices at arbitrary level, $k,$ and using it for sequence modeling rather than diffusion alone.

In terms of sequence construction, the nearest precedents are simplex embedding methods that optimize skip-gram objectives over sequences generated by simplicial walks \cite{Mikolov2013Efficient}. Simplex2vec learns simplex embeddings from random-walk co-occurrence statistics on simplicial complexes \cite{billings2019simplex2vec}. Hacker's $k$-simplex2vec method \cite{hacker2020ksimplex2vec} generalizes node2vec \cite{grover2016node2vec} to $k$-simplices by defining biased walks over upper and lower adjacencies and training a skip-gram model on the resulting sequences. Piaggesi et al. \cite{piaggesi2022effective} use simplicial embeddings for higher-order link prediction and reconstruction, again within an embedding-learning rather than sequence-modeling framework. Our approach also uses simplex sequences, but differs by training a transformer for contextual sequence modeling rather than learning only static embeddings.

More generally, simplex sequences can also be modeled by generic autoregressive sequence models and classical transition estimators, including first-order Markov chains \cite{Norris1997}, $n$-gram models \cite{Jurafsky2026speech}, recurrent neural networks such as GRUs \cite{cho2014learning} and LSTMs \cite{Hochreiter1997long}. Recent work has also explored sequence-style modeling on simplicial complexes. For example, TopoMamba \cite{Montagna2025topological} considers node-centered cell sequences rather than autoregressive language modeling over simplex tokens. However, these approaches, unlike ours, treat simplex trajectories as generic symbol sequences and do not explicitly encode orientation, incidence structure, or Hodge-theoretic relations, nor do they ground the transition process or representation space in simplicial topology.

A related line of work uses topological structures to improve learning on simplicial complexes. Zhou et al.\ \cite{zhou2023facilitating} translated random walk statistics into sign- and basis-invariant positional and structural encodings for GNNs, connecting node- and edge-level walk statistics to Hodge Laplacians. The Cellular Transformer \cite{ballester2024attending} and Generalized Simplicial Attention Networks \cite{battiloro2023gsan} define incidence-aware attention and Dirac-based operators to process simplex-associated features, while SCRaW1 \cite{frantzen2024learning} combines simplicial random walks with convolutions for supervised simplicial learning. In a molecular setting, TopoFormer~\cite{chen2024topoformer} uses persistent topological hyperdigraph Laplacians to construct multiscale topological sequences for transformer-based protein--ligand prediction, but does not model individual simplices as discrete sequence tokens. These methods share our interest in multi-order topological structure, but they generally operate on feature-bearing simplices and optimize downstream prediction tasks, rather than performing token modeling or next-token prediction over a large discrete simplex vocabulary.
\section{Method}\label{sec:method}
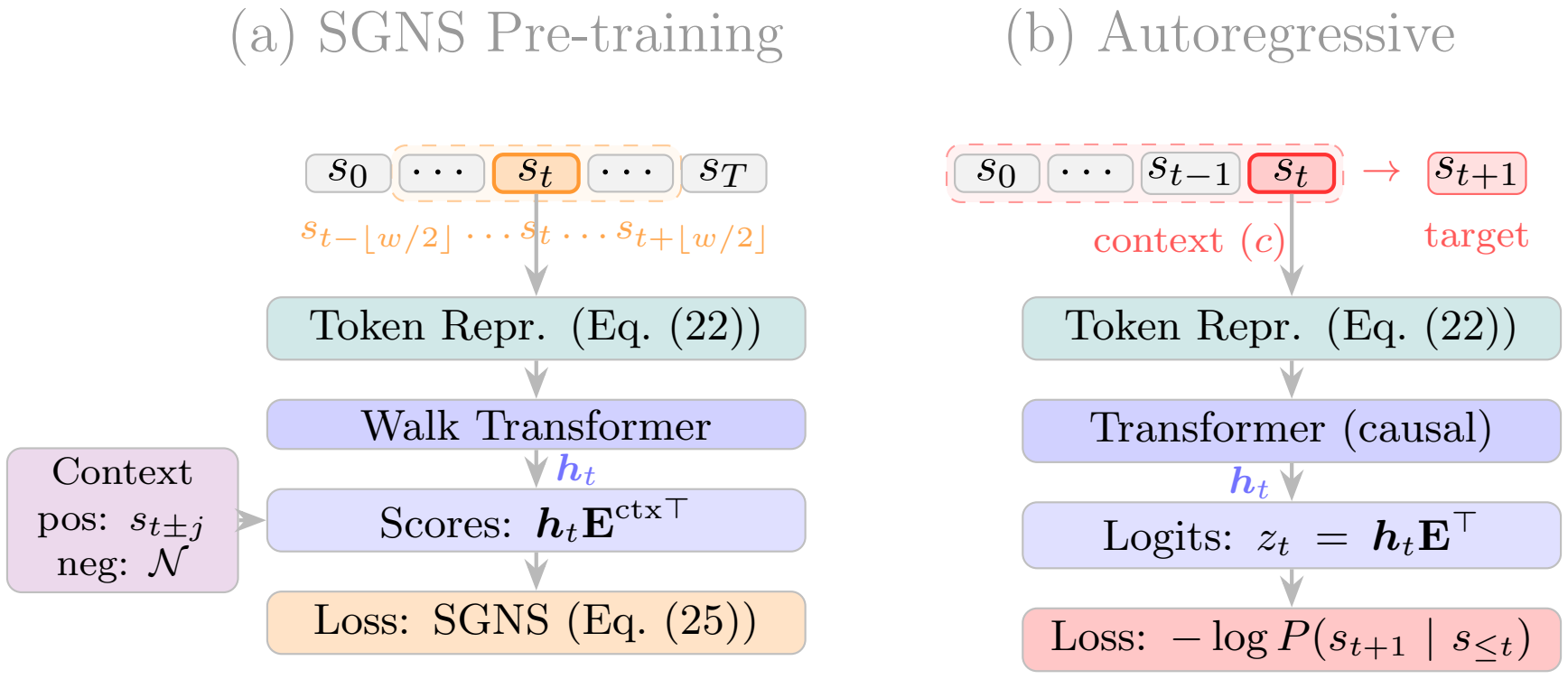
\begin{figure*}[ht]
\centering
\begin{tikzpicture}[
    >=Stealth,
    font=\small,
    tok/.style={
        draw=gray!50,
        rounded corners=2pt,
        minimum width=0.62cm,
        minimum height=0.27cm,
        align=center,
        inner sep=1pt,
        fill=gray!10
    },
    center_tok/.style={
        tok,
        draw=orange!80,
        fill=orange!25,
        thick
    },
    next_tok/.style={
        tok,
        draw=red!80,
        fill=red!20,
        thick
    },
    box/.style={
        draw=gray!50,
        rounded corners=3pt,
        minimum width=3.8cm,
        minimum height=0.28cm,
        text width=3.8cm,
        align=center,
        inner sep=2pt,
        font=\footnotesize
    },
    smallbox/.style={
        draw=gray!50,
        rounded corners=3pt,
        minimum width=1.55cm,
        minimum height=0.40cm,
        text width=1.55cm,
        align=center,
        inner sep=2pt,
        font=\scriptsize
    },
    title/.style={
        font=\large,
        text=gray!80
    }
]


\node[title] at (-2.65,8.5) {(a) SGNS Pre-training};

\node[tok] (sa) at (-3.8,7.5) {$s_0$};
\node[tok, right=0.05cm of sa] (sb) {$\cdots$};
\node[center_tok, right=0.05cm of sb] (sc) {$s_t$};
\node[tok, right=0.05cm of sc] (sd) {$\cdots$};
\node[tok, right=0.05cm of sd] (se) {$s_T$};

\begin{scope}[on background layer]
    \node[
        draw=orange!40,
        dashed,
        rounded corners=3pt,
        fill=orange!5,
        fit=(sb)(sc)(sd),
        inner sep=1.5pt
    ] {};
\end{scope}

\node[
    font=\scriptsize,
    text=orange!70,
    below=2pt of sc
]
{$s_{t-\lfloor w/2\rfloor}\ldots s_t\ldots
  s_{t+\lfloor w/2\rfloor}$};

\node[box, fill=teal!18, below=0.75cm of sc] (emb_sgns)
    {Token Repr. (Eq.~\eqref{eq:token})};

\node[box, fill=blue!18, below=0.28cm of emb_sgns] (trans_sgns)
    {Walk Transformer};

\node[box, fill=blue!12, below=0.28cm of trans_sgns] (score_sgns)
    {Scores: $\bm{h}_t \mathbf{E}^{\mathrm{ctx}\top}$};

\node[box, fill=orange!22, below=0.28cm of score_sgns] (loss_sgns)
    {Loss: SGNS (Eq.~\eqref{eq:SGNS})};

\node[
    smallbox,
    fill=violet!15,
    left=0.20cm of score_sgns
] (ctx_sgns)
{Context\\
pos: $s_{t\pm j}$\\
neg: $\mathcal{N}$};

\draw[->, thick, gray!55] (sc) -- (emb_sgns);
\draw[->, thick, gray!55] (emb_sgns) -- (trans_sgns);

\draw[->, thick, gray!55]
    (trans_sgns) -- (score_sgns)
    node[midway, right, font=\scriptsize, text=blue!55]
    {$\bm{h}_t$};

\draw[->, thick, gray!55]
    (ctx_sgns.east) -- (score_sgns.west);

\draw[->, thick, gray!55]
    (score_sgns) -- (loss_sgns);


\node[title] at (2.65,8.5) {(b) Autoregressive};

\node[tok] (ca) at (0.95,7.5) {$s_0$};
\node[tok, right=0.05cm of ca] (cb) {$\cdots$};
\node[tok, right=0.05cm of cb] (cc) {$s_{t-1}$};
\node[next_tok, right=0.05cm of cc] (cd) {$s_t$};

\node[
    font=\scriptsize,
    text=red!65,
    right=0.05cm of cd
] (arr) {$\rightarrow$};

\node[
    tok,
    right=0.05cm of arr,
    draw=red!60,
    fill=red!12
] (ce) {$s_{t+1}$};

\begin{scope}[on background layer]
    \node[
        draw=red!40,
        dashed,
        rounded corners=3pt,
        fill=red!5,
        fit=(ca)(cb)(cc)(cd),
        inner sep=1.5pt
    ] {};
\end{scope}

\node[
    font=\scriptsize,
    text=red!65,
    below=2pt of cc
] {context ($c$)};

\node[
    font=\scriptsize,
    text=red!65,
    below=2pt of ce
] {target};

\node[box, fill=teal!18, below=0.75cm of cd] (emb_ar)
     {Token Repr. (Eq.~\eqref{eq:token})};

\node[box, fill=blue!18, below=0.28cm of emb_ar] (trans_ar)
    {Transformer (causal)};

\node[box, fill=blue!12, below=0.28cm of trans_ar] (score_ar)
    {Logits: $z_t = \bm{h}_t \mathbf{E}^\top$};

\node[box, fill=red!22, below=0.28cm of score_ar] (loss_ar)
    {Loss: $-\log P(s_{t+1}\mid s_{\le t})$};

\draw[->, thick, gray!55]
    (cd) -- (emb_ar);

\draw[->, thick, gray!55]
    (emb_ar) -- (trans_ar);

\draw[->, thick, gray!55]
    (trans_ar) -- (score_ar)
    node[midway, left, font=\scriptsize, text=blue!55]
    {$\bm{h}_t$};

\draw[->, thick, gray!55]
    (score_ar) -- (loss_ar);

\end{tikzpicture}

\caption{%
SLM architecture for (a) SGNS pre-training and (b) autoregressive training.
Both objectives use the token representation in Eq.~\eqref{eq:token} followed by
a transformer. For SGNS pre-training, $\bm{h}_t$ is scored against
positive context simplices within the symmetric skip-gram window and
negative samples. For autoregressive training, a causal transformer
uses a context of length $c=32$ to predict the next simplex $s_{t+1}$.
}
\label{fig:slm-arch}
\end{figure*}

To train a sequence model on simplicial complexes, SLM constructs local random-walk trajectories through \(k\)-simplices that reflect the higher-order topology encoded in the Hodge \(k\)-Laplacian, and feeds the resulting sequences to a transformer encoder that produces contextual simplex representations (Figure~\ref{fig:slm-arch}). We first fix notation (Section~\ref{sec:prelim}), then describe the walk construction (Section~\ref{sec:random}) and the model (Section~\ref{sec:model}).

\subsection{Preliminaries}\label{sec:prelim}
\paragraph{Setup.} We work with a finite simplicial complex $K=\bigcup_{k=0}^{d} K_k$ of dimension $d$, where $K_k$ is the set of $k$-simplices and $n_k:=\#K_k$ denotes its cardinality. For example, for $k=0,1,2$, the sets $K_0$, $K_1$, and $K_2$ are the sets of vertices, edges, and triangles, respectively. Walks are generated at levels $0\le k\le k_{\max}\le d$; simplices of dimension $k_{\max}+1$, when present, are not walked on but supply the cofaces for upper adjacency at the top walk level. A $(k-1)$-simplex is called a \emph{face} of a $k$-simplex when it arises by dropping one vertex, and a $k$-simplex is called a \emph{coface} of each of its faces. After choosing an orientation for every simplex and fixing an ordering of the simplices at each dimension, let $\mathbf{B}_k\in\mathbb{R}^{n_{k-1}\times n_k}$ denote the oriented incidence matrix between $(k-1)$- and $k$-simplices. Each entry \([\mathbf{B}_k]_{ij}\in\{-1,0,+1\}\) records whether the \(i\)-th \((k-1)\)-simplex is a face of the \(j\)-th \(k\)-simplex, with the sign encoding their relative orientation. For positive diagonal weight matrices $\mathbf{W}_k,$ define the weighted lower and upper $k$-Laplacians by
\begin{equation}\label{eq:laplacian}
    \mathbf{L}_{k,\downarrow}:=\mathbf{W}_k\mathbf{B}_k^\top \mathbf{W}_{k-1}^{-1}\mathbf{B}_k,\qquad \mathbf{L}_{k,\uparrow}:=\mathbf{B}_{k+1}\mathbf{W}_{k+1}\mathbf{B}_{k+1}^\top \mathbf{W}_k^{-1},
\end{equation} 
 where $\mathbf{L}_{d,\uparrow}=0.$ Relying on \eqref{eq:laplacian}, the weighted Hodge $k$-Laplacian is 
\begin{equation}\label{eq:kHL}
    \mathbf{L}_k:=\mathbf{L}_{k,\downarrow}+\mathbf{L}_{k,\uparrow}.
\end{equation}
One may observe that if for all \(k\), \(\mathbf{W}_k=\mathbf{I}\) in \eqref{eq:laplacian}, then \eqref{eq:kHL} collapses to the unweighted Hodge Laplacian. For background on simplicial homology, boundary operators, and orientation conventions, see Hatcher~\cite{hatcher2002algebraic}. Throughout the construction and experiments, simplex orientations are fixed deterministically by the chosen vertex ordering and are held fixed thereafter.

\subsection{Lifted Markov Kernels for Simplicial Representation Learning}\label{sec:random}
Starting from data that live in a simplicial complex, we generate same-level simplicial sequences.

\paragraph{Node-level and higher-order walks.} At level \(k=0,\) the walk is derived directly from \(\mathbf{L}_0,\) as defined in \eqref{eq:kHL}. For a node \(s\) such that
\[
\sum_{j\neq s}|[\mathbf{L}_0]_{j,s}|>0,
\]
the walk moves to a distinct node \(i\neq s\) with probability
\[
\Pr(s\to i)
=
\frac{|[\mathbf{L}_0]_{i,s}|}
{\sum_{j\neq s}|[\mathbf{L}_0]_{j,s}|}.
\]
If the denominator is zero, we set \(\Pr(s\to s)=1\). 

For $k\ge 1,$ the off-diagonal entries of $\mathbf{L}_k$ are signed. They encode orientation-dependent topological information, but their signs prevent \(\mathbf L_k\) from being interpreted directly as a stochastic transition operator, since negative entries have no probabilistic interpretation. The goal is therefore to find a Markov kernel on an extended state space whose action, when projected back onto $K_k,$ recovers the dynamics governed by $\mathbf{L}_k.$

Motivated by \cite{schaub2020random}, we work on a doubled state space containing both orientations of each simplex. Define the lifted space $\widetilde K_k:=\{(\sigma,\varepsilon):\sigma\in K_k,\ \varepsilon\in\{+1,-1\}\}$ and consider 
\begin{equation}\label{eq:VkSk}
\mathbf{V}_k:=\begin{pmatrix}\mathbf{I}_{n_k}\\-\mathbf{I}_{n_k}\end{pmatrix}\in\R^{2n_k\times n_k},
\qquad
\mathbf{\Sigma}_k:=\begin{pmatrix}\mathbf{0}&\mathbf{I}_{n_k}\\ \mathbf{I}_{n_k}&\mathbf{0}\end{pmatrix}\in\R^{2n_k\times 2n_k}.
\end{equation}

Here, \(\mathbf \Sigma_k\) swaps the two oriented copies of each simplex and thus defines the symmetric and antisymmetric subspaces of the lifted space. The embedding \(\mathbf V_k\) maps \(\mathbb R^{n_k}\) into the antisymmetric subspace, since \(\mathbf\Sigma_k\mathbf V_k\mathbf x=-\mathbf V_k\mathbf x.\) Thus, reversing orientation changes the sign of the associated value. In this way, the antisymmetric subspace of the lifted space carries the signed information of $\mathbf{L}_k,$ while the full space admits a nonnegative kernel.
Next, we seek a column-stochastic matrix \(\widehat{\mathbf P}_k\in\R^{2n_k\times 2n_k}\) satisfying
\begin{equation}\label{eq:constraint}
  -\mathbf{L}_k\mathbf{V}_k^\top = 2\mathbf{V}_k^\top\widehat{\mathbf P}_k.
\end{equation}
Eq.~\eqref{eq:constraint} ensures that applying \(\widehat{\mathbf P}_k\) on the lifted space, $\widetilde K_k,$ and then projecting onto the antisymmetric sector recovers the action of \(-\tfrac12\mathbf L_k.\) Thus, \(\widehat{\mathbf P}_k\) is not merely a stochastic approximation, it is a Markov realization of the same Hodge operator that encodes the simplicial geometry used by the model.

\paragraph{Score matrices.}The constraint in Eq.~\eqref{eq:constraint} fixes the signed antisymmetric component of the lifted kernel, but it does not uniquely determine the stochastic realization. In particular, the remaining freedom may be used to construct an elementwise nonnegative, column-stochastic kernel. We therefore introduce the following incidence-based score matrices as one explicit and local choice for defining the proposal distribution.

For any matrix \(\mathbf A,\) denote $\mathbf A^+ := \max(\mathbf A,\mathbf 0),
\mathbf A^- := \max(-\mathbf A,\mathbf 0),$ with the maximum taken elementwise, so that $\mathbf A=\mathbf A^+-\mathbf A^-.$ The lifted incidence matrices defined by
\begin{equation}\label{eq:lifted-incidence}
    \widehat{\mathbf{B}}_k
    :=
    \mathbf{B}_k\mathbf{V}_k^\top
    =
    (\mathbf{B}_k,-\mathbf{B}_k)
    \in\R^{n_{k-1}\times 2n_k},
    \qquad
    \widehat{\mathbf{B}}_{k+1}
    :=
    \mathbf{V}_k\mathbf{B}_{k+1}
    \in\R^{2n_k\times n_{k+1}},
\end{equation}
allow us to define nonnegative lifted adjacency scores for downward moves through shared \((k-1)\)-faces,
\begin{equation}\label{eq:lifted-scores-down}
\mathbf{\widehat{M}}_{k,\downarrow}^{(-,+)}
:=
(\widehat{\mathbf{B}}_k^-)^\top
\mathbf{W}_{k-1}^{-1}
\widehat{\mathbf{B}}_k^+,
\qquad
\mathbf{\widehat{M}}_{k,\downarrow}^{(+,-)}
:=
(\widehat{\mathbf{B}}_k^+)^\top
\mathbf{W}_{k-1}^{-1}
\widehat{\mathbf{B}}_k^-,
\end{equation}
and for upward moves through shared \((k+1)\)-cofaces,
\begin{equation}\label{eq:lifted-scores-up}
\mathbf{\widehat{M}}_{k,\uparrow}^{(+,-)}
:=
\widehat{\mathbf{B}}_{k+1}^+
\mathbf{W}_{k+1}
(\widehat{\mathbf{B}}_{k+1}^-)^\top,
\qquad
\mathbf{\widehat{M}}_{k,\uparrow}^{(-,+)}
:=
\widehat{\mathbf{B}}_{k+1}^-
\mathbf{W}_{k+1}
(\widehat{\mathbf{B}}_{k+1}^+)^\top.
\end{equation}
Here the source simplex denotes the current position of the walk and the target simplex denotes the candidate next step. The superscripts record the complementary orientation pairing of target and source in the lifted space. For example, \( (-,+) \) indicates that the target carries orientation \(-\) and the source carries orientation \(+\). Only the complementary pairings \((-,+)\) and \((+,-)\) are used in this proposal construction; same-orientation score matrices are not required.

Because the walk ultimately records the underlying unoriented \(k\)-simplex, we extract simplex-level score matrices from the corresponding orientation blocks of the lifted adjacency scores in Eqs.~\eqref{eq:lifted-scores-down}--\eqref{eq:lifted-scores-up}. Using
\[
(\widehat{\mathbf B}_k)^+
=
(\mathbf B_k^+,\mathbf B_k^-),
\qquad
(\widehat{\mathbf B}_k)^-
=
(\mathbf B_k^-,\mathbf B_k^+),
\]
and the analogous block decomposition for \(\widehat{\mathbf B}_{k+1}^{\pm}\), the downward scores are
\begin{equation}\label{eq:collapsed-scores-down}
\mathbf{M}_{k,\downarrow}^{(-,+)}
:=
(\mathbf{B}_k^+)^\top
\mathbf{W}_{k-1}^{-1}
\mathbf{B}_k^+,
\qquad
\mathbf{M}_{k,\downarrow}^{(+,-)}
:=
(\mathbf{B}_k^-)^\top
\mathbf{W}_{k-1}^{-1}
\mathbf{B}_k^-,
\end{equation}
and the upward scores are
\begin{equation}\label{eq:collapsed-scores-up}
\mathbf{M}_{k,\uparrow}^{(+,-)}
:=
\mathbf{B}_{k+1}^+
\mathbf{W}_{k+1}
(\mathbf{B}_{k+1}^+)^\top,
\qquad
\mathbf{M}_{k,\uparrow}^{(-,+)}
:=
\mathbf{B}_{k+1}^-
\mathbf{W}_{k+1}
(\mathbf{B}_{k+1}^-)^\top.
\end{equation}

These matrices retain the corresponding local downward and upward adjacency structure over \(K_k\) while avoiding the cost of working directly with the full \(2n_k\times 2n_k\) lifted score matrices. Importantly, they are not uniquely determined by the realization constraint in Eq.~\eqref{eq:constraint}; rather, they provide a concrete incidence-informed choice for the otherwise free proposal mechanism. Alternative proposal scores could be used provided that the resulting kernel satisfies the required nonnegativity, stochasticity, and realization conditions.

\paragraph{Local transition proposal.} For any nonnegative matrix \(\mathbf M,\) define the column normalization \(P(\mathbf{M})
:=
\mathbf{M}\,\diag(\mathbf{M}^\top\mathbf{1})^\dagger,\) where \(\dagger\) denotes the Moore-Penrose pseudoinverse applied to the diagonal. Given coefficients \(\alpha_1,\ldots,\alpha_4\ge 0\) with \(\sum_{r=1}^4\alpha_r=1,\) the geometric mixture is given by
\begin{equation*}\label{eq:Ggeom}
  \mathbf{G}_{k,\mathrm{geom}}
  := \alpha_1 P\!\left(\mathbf{M}_{k,\downarrow}^{(-,+)}\right)
  +  \alpha_2 P\!\left(\mathbf{M}_{k,\downarrow}^{(+,-)}\right)
  +  \alpha_3 P\!\left(\mathbf{M}_{k,\uparrow}^{(+,-)}\right)
  +  \alpha_4 P\!\left(\mathbf{M}_{k,\uparrow}^{(-,+)}\right),
\end{equation*}
where the simplex-level score matrices are defined in \eqref{eq:collapsed-scores-down}- \eqref{eq:collapsed-scores-up}. Here $\mathbf{G}_{k,\mathrm{geom}}$ serves as an unnormalized proposal distribution in the sense of Metropolis–Hastings-style random walks: it assigns candidate transition weights to Hodge-adjacent simplices before normalization and restriction to the local neighborhood. In all experiments, and in the explicit construction used in
Proposition~1 below, we set \(\alpha_1=\alpha_2=\alpha_3=\alpha_4=0.25.\) To ensure locality, we restrict to the neighborhood induced by $\mathbf{L}_k$ defined in \eqref{eq:kHL}. For a source simplex \(s\in[n_k]=\{1,\ldots,n_k\},\) let \(\mathcal{N}(s)
:=
\{j\in[n_k]:[\mathbf{L}_k]_{j,s}\neq 0\}\cup\{s\},\) and define the local transition proposal
\begin{equation}\label{eq:prestrict-collapsed}
  \mathbf{p}^{(s)}(j) :=
\begin{cases} 
    \dfrac{\mathbf{1}_{\{j\in\mathcal{N}(s)\}}[\mathbf{G}_{k,\mathrm{geom}}]_{j,s}}
    {\sum_{\ell \in \mathcal{N}(s)} [\mathbf{G}_{k,\mathrm{geom}}]_{\ell,s}}
    & \text{if } \sum_{\ell \in \mathcal{N}(s)} [\mathbf{G}_{k,\mathrm{geom}}]_{\ell,s} > 0, \\[2ex]
    \delta_s(j) & \text{otherwise.}
\end{cases}
\end{equation}

\paragraph{Kernel Construction.}The local transition proposal \(\mathbf p^{(s)}\) distributes mass over neighboring \(k\)-simplices in the unoriented complex, $K_k$, but the lift constraint \eqref{eq:constraint} requires a kernel on lifted space $\widetilde{K}_k$. To construct such a kernel, observe that \(\mathbf \Sigma_k\) defined in \eqref{eq:VkSk} decomposes the lifted space into antisymmetric and symmetric components, respectively, using
\begin{equation*}
    \Pi_{k,-}:=\tfrac12(\mathbf{I}_{2n_k}-\mathbf{\Sigma}_k), \qquad \Pi_{k,+}:=\tfrac12(\mathbf{I}_{2n_k}+\mathbf{\Sigma}_k).
\end{equation*}
Every lifted kernel satisfying \eqref{eq:constraint} must contain the term $-\tfrac14\mathbf V_k\mathbf L_k\mathbf V_k^\top.$ The remaining symmetric component lies in the null space of \(\mathbf V_k^\top,\) and can therefore be selected to render the full operator nonnegative and column-stochastic. This requires a compatible choice of simplex weights across dimensions. Although the kernel above is written for a fixed walk level $k$, the weights must satisfy suitable domination conditions across adjacent simplex dimensions. We first give a convenient recursive construction of such weights and then state the inequalities actually required by the kernel construction; we use $m$ below as the dimension index.

\paragraph{Simplex weights.} Let \(d\) denote the highest nonempty dimension of the complex. In particular, \(d\) may equal \(k_{\max}+1\) when upper adjacency for the top active walk level is available. Set \(w_d(\eta)=1\) for all \(\eta\in K_d.\) For \(m=d-1,d-2,\dots,0,\) let \(d_{m,\uparrow}^w(\tau)=\sum_{\upsilon\supset \tau} w_{m+1}(\upsilon),\) where the index \(\upsilon\supset\tau\) denotes that \(\upsilon\) is an \((m+1)\)-coface of the \(m\)-simplex \(\tau,\) and define the simplex weights
\begin{equation}\label{eq:weight-rule}
  w_m(\tau):=\max\!\bigl((m+2)\,d_{m,\uparrow}^w(\tau),\,1\bigr),
\end{equation}
that satisfy
\begin{equation}\label{eq:ineq-star}
  w_m(\tau)\ge (m+2)\,d_{m,\uparrow}^w(\tau), \qquad w_m(\tau)\ge 1.
\end{equation}
The recursion in Eq.~\eqref{eq:weight-rule} is the choice used in our experiments and provides one convenient set of weights satisfying Eq.~\eqref{eq:ineq-star}. The kernel construction below requires only the inequalities in Eq.~\eqref{eq:ineq-star}.

These weights act as a normalization choice. They rescale the entries of $\mathbf{L}_k$ without altering the underlying adjacency structure or topological information encoded in $\mathbf{B}_k.$ We set $\mathbf W_m:=\diag(w_m)$ in Eq.~\eqref{eq:laplacian}, so these weights fix the Laplacians $\mathbf L_k$ used throughout this section.

For any positive simplex weights satisfying Eq.~\eqref{eq:ineq-star}, define for each source simplex \(s\in[n_k]\)
\begin{equation}\label{eq:engine}
    \mathbf{b}^{(s)}:=\tfrac{1}{4}|[\mathbf{L}_k]_{:,s}|,\qquad \rho_s:=\tfrac{1}{2}-\mathbf{1}^\top\mathbf{b}^{(s)},\qquad \mathbf{u}^{(s)}:=\mathbf{b}^{(s)}+\rho_s\mathbf{p}^{(s)}.
\end{equation}
The vector \(\mathbf b^{(s)}\) gives the minimal nonnegative mass needed to dominate the signed antisymmetric term componentwise, while \(\rho_s\mathbf p^{(s)}\) distributes the remaining mass locally. Construct \(\mathbf{U}_k\in\R^{n_k\times 2n_k}\) by \((\mathbf{U}_k)_{:,s}=(\mathbf{U}_k)_{:,n_k+s}=\mathbf{u}^{(s)}\) and define
\begin{equation}\label{eq:Pfinal}
  \widehat{\mathbf{P}}_k := -\tfrac14\mathbf{V}_k\mathbf{L}_k\mathbf{V}_k^\top+\begin{pmatrix}\mathbf{U}_k\\\mathbf{U}_k\end{pmatrix}.
\end{equation}

Theorem \ref{thm:main} shows that this construction generates a local Markov lift.
\begin{theorem}\label{thm:main}
For a lifted state \(c\in[2n_k]\), let \(i(c)=c\) if \(c\le n_k\) and \(i(c)=c-n_k\) otherwise. If the simplex weights satisfy Eq.~\eqref{eq:ineq-star}, then, for every \(1\le k\le k_{\max}\), \(\widehat{\mathbf P}_k\) in \eqref{eq:Pfinal} satisfies \eqref{eq:constraint}, is elementwise nonnegative and column-stochastic, and is local: for every lifted source state \(c\), \(\supp([\widehat{\mathbf P}_k]_{:,c})\) is contained in the lifted states whose underlying \(k\)-simplices lie in \(\mathcal N(i(c))\).
\end{theorem}
\begin{proof}

Write
\begin{equation*}\label{eq:Phat-decomp}
    \widehat{\mathbf{P}}_k = \widehat{\mathbf{P}}_{k,-} + \widehat{\mathbf{P}}_{k,+},
    \qquad
    \widehat{\mathbf{P}}_{k,-} := -\tfrac{1}{4}\mathbf{V}_k\mathbf{L}_k\mathbf{V}_k^\top,
    \qquad
    \widehat{\mathbf{P}}_{k,+} :=
    \begin{pmatrix}\mathbf{U}_k\\\mathbf{U}_k\end{pmatrix},
\end{equation*}
where, for each \(s\in[n_k]\), $\mathbf{U}_k$ has columns $(\mathbf{U}_k)_{:,s} = (\mathbf{U}_k)_{:,n_k+s} = \mathbf{u}^{(s)}$. We verify the lift constraint in Eq.~\eqref{eq:constraint}, nonnegativity, column stochasticity, and locality in turn.

\noindent\textbf{Lift constraint.}
Since $\mathbf{V}_k^\top\mathbf{V}_k = 2\mathbf{I}_{n_k}$ and the two orientation blocks of $\widehat{\mathbf{P}}_{k,+}$ are identical, $\mathbf{V}_k^\top\widehat{\mathbf{P}}_{k,+} = 0$. Therefore,
\begin{equation*}\label{eq:lift-check}
    2\mathbf{V}_k^\top\widehat{\mathbf{P}}_k
    = 2\mathbf{V}_k^\top\widehat{\mathbf{P}}_{k,-}
    = 2\mathbf{V}_k^\top\!\left(-\tfrac{1}{4}\mathbf{V}_k\mathbf{L}_k\mathbf{V}_k^\top\right)
    = -\mathbf{L}_k\mathbf{V}_k^\top,
\end{equation*}
Thus \(\widehat{\mathbf P}_k\) satisfies the lift constraint in Eq.~\eqref{eq:constraint}.

\noindent\textbf{Nonnegativity.}
The antisymmetric part expands as
\begin{equation}\label{eq:Pminus-expand}
    \widehat{\mathbf{P}}_{k,-}
    = \begin{pmatrix}
        -\tfrac{1}{4}\mathbf{L}_k & \tfrac{1}{4}\mathbf{L}_k \\
         \tfrac{1}{4}\mathbf{L}_k & -\tfrac{1}{4}\mathbf{L}_k
      \end{pmatrix},
\end{equation}
Fix a lifted source column corresponding to the underlying simplex \(s\in[n_k]\). For each target simplex \(j\), the two lifted entries contributed by \(\widehat{\mathbf P}_{k,-}\) are \(  \pm \tfrac{1}{4}[\mathbf L_k]_{j,s}.\) Thus it is enough to add at least \(    \tfrac{1}{4}|[\mathbf L_k]_{j,s}|\) to both lifted target entries.
By Eq.~\eqref{eq:engine}, since \(\mathbf p^{(s)}\ge 0\), it follows that $\mathbf{u}^{(s)} \ge \mathbf{b}^{(s)}$ whenever \(\rho_s\ge 0\). It remains to prove \(\rho_s\ge 0\), or equivalently $\|[\mathbf{L}_k]_{:,s}\|_1 \le 2.$ Fix the \(k\)-simplex \(\sigma_s\in K_k\).  We bound the upward and downward columns separately.

\noindent\textit{Upward bound.}
If there are no \((k+1)\)-cofaces of \(k\)-simplices, then \(\mathbf L_{k,\uparrow}=0\), and hence \(\|[\mathbf L_{k,\uparrow}]_{:,s}\|_1=0\le 1.\)
Otherwise, since $\mathbf{W}_k^{-1}\mathbf{e}_s = w_k(\sigma_s)^{-1}\mathbf{e}_s$,
\begin{equation*}\label{eq:Lup-col}
    [\mathbf{L}_{k,\uparrow}]_{:,s}
    = \frac{1}{w_k(\sigma_s)}\,\mathbf{B}_{k+1}\mathbf{W}_{k+1}\mathbf{B}_{k+1}^\top\mathbf{e}_s.
\end{equation*}
The vector $\mathbf{B}_{k+1}^\top\mathbf{e}_s$ is supported exactly on the $(k+1)$-simplices $\eta \supset \sigma_s$, with entries $\pm 1$. Therefore, for each $j$,
\begin{equation*}
        \bigl|[\mathbf{L}_{k,\uparrow}]_{j,s}\bigr|
    \le \frac{1}{w_k(\sigma_s)}\sum_{\substack{\eta \supset \sigma_s \\ \eta \supset \sigma_j}} w_{k+1}(\eta).
\end{equation*}
Summing over $j$ and exchanging the order of summation,
\begin{equation*}
        \bigl\|[\mathbf{L}_{k,\uparrow}]_{:,s}\bigr\|_1
    \le \frac{1}{w_k(\sigma_s)}\sum_{\eta \supset \sigma_s} w_{k+1}(\eta)\,\#\{\text{$k$-faces of $\eta$}\}.
\end{equation*}
Each $(k+1)$-simplex has exactly $k+2$ faces of dimension $k$, so
\begin{equation*}
    \bigl\|[\mathbf{L}_{k,\uparrow}]_{:,s}\bigr\|_1
    \le \frac{(k+2)\,d_{k,\uparrow}^w(\sigma_s)}{w_k(\sigma_s)}.
\end{equation*}
By Eq.~\eqref{eq:ineq-star}, $w_k(\sigma_s) \ge (k+2)\,d_{k,\uparrow}^w(\sigma_s)$, hence
\begin{equation}\label{eq:Lup-bound}
    \|[\mathbf{L}_{k,\uparrow}]_{:,s}\|_1 \le 1
\end{equation}

\noindent\textit{Downward bound.}
Since \(k\ge 1\), the downward component is defined. From $\mathbf{L}_{k,\downarrow} = \mathbf{W}_k\mathbf{B}_k^\top\mathbf{W}_{k-1}^{-1}\mathbf{B}_k$, the $(j,s)$ entry is
\begin{equation*}
    [\mathbf{L}_{k,\downarrow}]_{j,s}
    = w_k(\sigma_j)\sum_{\tau \in K_{k-1}}
    (\mathbf{B}_k)_{\tau,j}\,\frac{1}{w_{k-1}(\tau)}\,(\mathbf{B}_k)_{\tau,s}.
\end{equation*}
Using $|(\mathbf{B}_k)_{\tau,\ell}| \le 1$ and summing over $j$,
\begin{equation*}
        \bigl\|[\mathbf{L}_{k,\downarrow}]_{:,s}\bigr\|_1
    \le \sum_{\tau \subset \sigma_s}\frac{1}{w_{k-1}(\tau)}\sum_{j:\,\tau \subset \sigma_j} w_k(\sigma_j)
    = \sum_{\tau \subset \sigma_s}\frac{d_{k-1,\uparrow}^w(\tau)}{w_{k-1}(\tau)}.
\end{equation*}
Applying Eq.~\eqref{eq:ineq-star} with $m = k-1$ gives $w_{k-1}(\tau) \ge (k+1)\,d_{k-1,\uparrow}^w(\tau)$, so each summand is at most $1/(k+1)$. Since a \(k\)-simplex  has exactly $k+1$ faces of dimension $k-1$,
\begin{equation}\label{eq:Ldown-bound}
    \bigl\|[\mathbf{L}_{k,\downarrow}]_{:,s}\bigr\|_1 \le 1.
\end{equation}
Combining Eqs. ~\eqref{eq:Lup-bound} and~\eqref{eq:Ldown-bound}, $\|[\mathbf{L}_k]_{:,s}\|_1 \le 2.$ Therefore \(\mathbf 1^\top \mathbf b^{(s)}
    =
    \tfrac{1}{4}\|[\mathbf L_k]_{:,s}\|_1
    \le
    \tfrac{1}{2},\) and then $\rho_s \ge 0.$ By the entrywise domination argument above, every entry of \(\widehat{\mathbf P}_k\) is nonnegative.

\noindent\textbf{Column stochasticity.}
From~Eq.~\eqref{eq:Pminus-expand}, the two blocks of $\widehat{\mathbf{P}}_{k,-}$ cancel in each column sum, so $\mathbf{1}^\top\widehat{\mathbf{P}}_{k,-} = 0$.  Now fix a lifted column \(c\in[2n_k]\), and let \(i=i(c)\) be its underlying unoriented simplex index, namely $i(c)=c$ if $c\le n_k$ and $i(c)=c-n_k$ otherwise.
Since \(\mathbf p^{(i)}\) is a probability vector by Eq.~\eqref{eq:prestrict-collapsed}, we have \(\mathbf 1^\top \mathbf p^{(i)}=1\). Therefore
\begin{equation*}\label{eq:col-sum-u}
    \mathbf{1}^\top\mathbf{u}^{(i)}
    = \mathbf{1}^\top\mathbf{b}^{(i)}
    + \rho_i \mathbf{1}^\top\mathbf{p}^{(i)}
    = \mathbf{1}^\top\mathbf{b}^{(i)} + \rho_i
    = \tfrac{1}{2}.
\end{equation*}
Since the column of $\widehat{\mathbf{P}}_{k,+}$ is $(\mathbf{u}^{(i)\top}, \mathbf{u}^{(i)\top})^\top$, it sums to $2 \cdot \tfrac{1}{2} = 1$, and so $\mathbf{1}^\top\widehat{\mathbf{P}}_k = \mathbf{1}^\top$.

\noindent\textbf{Locality.}
Fix a lifted column \(c\in[2n_k]\), and let \(i=i(c)\) be its underlying unoriented simplex index. By construction, $\operatorname{supp}(\mathbf{b}^{(i)}) \subseteq \mathcal{N}(i)$ and $\operatorname{supp}(\mathbf{p}^{(i)}) \subseteq \mathcal{N}(i)$, hence $\operatorname{supp}(\mathbf{u}^{(i)}) \subseteq \mathcal{N}(i)$. From Eq.~\eqref{eq:Pminus-expand}, the antisymmetric part can have nonzero entries in column \(c\) only in lifted rows corresponding to simplices \(j\) such that $[\mathbf L_k]_{j,i}\ne 0.$ By definition, such \(j\) belong to \(\mathcal N(i)\). The symmetric part \(\widehat{\mathbf P}_{k,+}\) has support determined by \(\mathbf u^{(i)}\), which is also contained in \(\mathcal N(i)\). Hence the full column $[\widehat{\mathbf{P}}_k]_{:,c}$ is supported only on lifted states associated with simplices in \(\mathcal N(i(c))\). This proves locality. 
\end{proof}

\begin{remark}\label{rem:spectral}
The antisymmetric subspace $\im(\mathbf{V}_k)$ is invariant under  $\widehat{\mathbf P}_k.$ This follows directly from the lift  constraint: the symmetric completion $\widehat{\mathbf{P}}_{k,+}$ annihilates every vector in $\im(\mathbf{V}_k)$ since $\mathbf{U}_k\mathbf{x} - \mathbf{U}_k\mathbf{x} = 0,$ and using $\mathbf{V}_k^\top\mathbf{V}_k=2\mathbf{I}_{n_k}$ gives $\widehat{\mathbf{P}}_k(\mathbf{V}_k\mathbf{x})
=-\tfrac{1}{2}\mathbf{V}_k(\mathbf{L}_k\mathbf{x})$ for every $\mathbf{x}\in\mathbb{R}^{n_k}.$ Consequently, if $\mathbf{L}_k\mathbf{x}
=\theta \mathbf{x}$ then $\mathbf{V}_k\mathbf{x}$ is an eigenvector of $\widehat{\mathbf P}_k$ with eigenvalue $-\theta/2,$ so the spectrum of $\widehat{\mathbf P}_k$ on the antisymmetric subspace is exactly $-\tfrac{1}{2}$ times the spectrum of $\mathbf{L}_k.$
\end{remark}

\textbf{Collapsed transition law.}
The lifted kernel \(\widehat{\mathbf P}_k\) defined in \eqref{eq:Pfinal} moves between oriented copies of \(k\)-simplices, whereas the sampled walk records only the underlying unoriented simplex. We therefore define \(q(j\mid s)\) to be the probability that the lifted walk, starting from either orientation of simplex \(s\), moves to either orientation of simplex \(j\). Equivalently, \(q\) is the collapsed transition law on \(K_k\) induced by \(\widehat{\mathbf P}_k.\) For \(s\in[n_k]\) and either lifted source state \(c\in\{s,n_k+s\},\)
\begin{equation}\label{eq:qlaw}
q(j\mid s)
  :=
  [\widehat{\mathbf P}_k]_{j,c}
  +
  [\widehat{\mathbf P}_k]_{n_k+j,c}
  =
  2\mathbf{u}^{(s)}(j)
  =
  \tfrac12\,|[\mathbf{L}_k]_{j,s}|
  +
  2\rho_s\,\mathbf{p}^{(s)}(j).
\end{equation}
The orientation signs are not lost: while the collapsed law determines the underlying simplex of the next state, the corresponding lifted transition determines its orientation. For any \(j\) such that \(q(j\mid s)>0\), moving from $s$ (orientation $\varepsilon$) to $j$, the lifted kernel keeps the orientation with probability
\begin{equation}\label{eq:orient}
  \Pr(\varepsilon'=\varepsilon\mid s\to j)
  =\frac12-\frac{[\mathbf L_k]_{j,s}}
  {8\,\mathbf u^{(s)}(j)},
\end{equation}
which lies in $[0,1]$ since $\mathbf u^{(s)}(j)\ge\tfrac14|[\mathbf L_k]_{j,s}|$. Each step thus yields a simplex and its orientation, which is the token orientation.

The signed antisymmetric part of \(\widehat{\mathbf P}_k\) cancels when the two target orientations of \(j\) are summed, so the unoriented marginal depends only on the symmetric completion \(2\mathbf u^{(s)}(j)\).  For \(k\ge 1\), the kernel \(q(j\mid s)\) may assign mass to the self-loop \(j=s\). In our experiments, we condition on moving to a different simplex so that each sampled step contributes a nontrivial Hodge-adjacent transition. Whenever \(\sum_{\ell\neq s} q(\ell\mid s)>0\), the implemented transition law is
\begin{equation}\label{eq:mv}
q^{\mathrm{mv}}(j\mid s)
:=
\frac{q(j\mid s)\,\mathbf 1_{\{j\neq s\}}}{\sum_{\ell\neq s} q(\ell\mid s)}.
\end{equation}
The transition law $q^{\mathrm{mv}}(j\mid s)$ governs the walk over the underlying simplices in $K_k$, while the lifted transition retains the corresponding orientation state. Iterating from a starting simplex produces a trajectory $(\sigma_0,\sigma_1,\ldots,\sigma_T)$ of fixed length $T$, where consecutive simplices are Hodge-adjacent by construction. We suppress the retained orientation component in the trajectory notation.
\paragraph{Autoregression: Next-Simplex Prediction.}
For \(k\ge 1\), the transition law \(q^{\mathrm{mv}}(\cdot\mid s)\) in Eq.~\eqref{eq:mv}
depends on \(\mathbf B_{k+1}\) through the upward scores in Eq.~\eqref{eq:collapsed-scores-up}. Define
\begin{equation}\label{eq:dk}
    \mathcal{D}_{\le k}(K)
    :=
    \left(
    \{\mathbf{B}_r^K\}_{r=1}^{k},
    \{\mathbf{W}_r^K\}_{r=0}^{k}
    \right).
\end{equation}
The following proposition shows that this lower-dimensional information is not sufficient, in general, to determine the next-simplex transition law.

\begin{proposition}
\label{prop:main-bayes}
Fix \(k\ge 1\). There exist weighted simplicial complexes \(K,K'\) with
\[
\mathcal D_{\le k}(K)=\mathcal D_{\le k}(K'),
\]
and a common oriented \(k\)-simplex \((\sigma,\varepsilon)\) such that
\[
q_K^{\mathrm{mv}}(\cdot\mid\sigma)
\neq
q_{K'}^{\mathrm{mv}}(\cdot\mid\sigma).
\]
Consequently, any representation \(\Phi\) depending only on \(\mathcal D_{\le k}\) assigns the same representation to \((\sigma,\varepsilon)\) in the two complexes while failing to determine its next-simplex transition law.
\end{proposition}

\begin{proof}
Let
\[
S^{k+1}=[v_0,\ldots,v_{k+1}]
\]
be the abstract \((k+1)\)-simplex, and let \(S^{k+1}_{\le k}\) denote its faces of dimension at most \(k\). Set
\[
K:=S^{k+1}_{\le k},
\qquad
K':=S^{k+1},
\]
and write
\[
\sigma_i
=
[v_0,\ldots,\widehat{v_i},\ldots,v_{k+1}],
\qquad
0\le i\le k+1,
\]
for their common \(k\)-simplices. Fix the common oriented simplex \((\sigma_0,+1)\).

Assign the unique \((k+1)\)-simplex of \(K'\) weight \(1\), and assign every common \(k\)-simplex weight \(k+2\) in both complexes. For every common \((k-1)\)-simplex \(\tau\), set
\[
w_{k-1}^K(\tau)
=
w_{k-1}^{K'}(\tau)
=
2(k+1)(k+2),
\]
and choose the remaining lower-dimensional weights identically in \(K\) and \(K'\), recursively downward, so that Eq.~\eqref{eq:ineq-star} holds.

Since \(K\) and \(K'\) have identical simplices and weights through dimension \(k\),
\[
\mathbf B_r^K=\mathbf B_r^{K'},
\qquad
1\le r\le k,
\]
and
\[
\mathbf W_r^K=\mathbf W_r^{K'},
\qquad
0\le r\le k.
\]
Hence
\[
\mathcal D_{\le k}(K)=\mathcal D_{\le k}(K'),
\]
so every representation depending only on \(\mathcal D_{\le k}\) assigns the same representation to \((\sigma_0,+1)\) in the two
complexes.

The complexes differ only in their upper-incidence structure: \(K\) has no \((k+1)\)-simplex, whereas in \(K'\) all \(\sigma_0,\ldots,\sigma_{k+1}\) are faces of the unique \((k+1)\)-simplex. Substituting the above weights into Eqs.~\eqref{eq:collapsed-scores-down}--\eqref{eq:qlaw} gives
\[
q_K(\sigma_1\mid\sigma_0)
-
q_K(\sigma_2\mid\sigma_0)
=
\frac{1}
{8\left\lceil (k+1)/2\right\rceil}
>0,
\]
whereas
\[
q_{K'}(\sigma_1\mid\sigma_0)
-
q_{K'}(\sigma_2\mid\sigma_0)
=
\frac{
\left\lfloor (k+1)/2\right\rfloor+1
-
2\left\lceil (k+1)/2\right\rceil
}{
12
\left\lceil (k+1)/2\right\rceil
\left(
\left\lfloor (k+1)/2\right\rfloor+1
\right)
}
\le 0.
\]
The explicit calculation is given in Appendix~\ref{app:prop1-calculation}. Therefore
\[
q_K(\cdot\mid\sigma_0)
\neq
q_{K'}(\cdot\mid\sigma_0).
\]

Finally, Eq.~\eqref{eq:mv} rescales all non-self transition probabilities from \(\sigma_0\) by the same positive normalization
constant. Hence
\[
q_K^{\mathrm{mv}}(\cdot\mid\sigma_0)
\neq
q_{K'}^{\mathrm{mv}}(\cdot\mid\sigma_0).
\]
\end{proof}

\paragraph{Bayes-optimal consequence.}
Let
\[
X=(C,\sigma,\varepsilon),
\qquad
C\in\{K,K'\},
\]
let \(Y\) denote the next underlying simplex generated according to \(q_C^{\mathrm{mv}}(\cdot\mid\sigma)\), and let
\[
G=\Phi(X).
\]
Assign positive probability to both complexes. Proposition~\ref{prop:main-bayes} gives two states with the same representation \(G\) but different conditional distributions of \(Y\). Therefore
\[
H(Y\mid G)-H(Y\mid X)
=
I(Y;X\mid G)
>0.
\]
Hence a representation depending only on \(\mathcal D_{\le k}\) can incur a strictly larger Bayes-optimal log loss for next-simplex prediction, a gap we investigate empirically in Section~\ref{sec:experiments}.

\begin{remark}
The inequality above is an infinite-sample statement. It shows that representations depending only on \(\mathcal D_{\le k}(K)\) can lose predictive information, but it does not imply worse performance at every
finite sample size, where estimation error, regularization, and inductive bias also matter.
\end{remark}

\subsection{SLM Architecture and Training}\label{sec:model}
Given the walks from Section~\ref{sec:random}, SLM uses a vocabulary and encoder shared across simplex levels to map each token to an input representation that combines the simplex's identity and faces with its dimension and orientation. A transformer encoder then contextualizes these tokens, and training uses a skip-gram objective computed separately for each simplex level. Final simplex representations average the contextual states over all occurrences in the sampled walks. We describe each component in turn.
\paragraph{Token Representation.} 
Each walk token is represented as \((s_t,k_t,o_t)\), where \(s_t\) identifies the simplex, \(k_t\) is its dimension, and \(o_t\in\{-1,0,+1\}\) records its orientation sign, where $o_t = 0$ for vertices (which have no orientation). To expose local simplicial structure, the identity embedding is made boundary-aware: nodes use their identity embeddings directly, edges incorporate their boundary nodes, and triangles incorporate their boundary edges. Formally, the input at position $t$ is given by
\begin{equation}\label{eq:token}
\mathbf{z}_t =
\operatorname{LN}\!\left(
\widetilde{\mathbf{E}}^{\mathrm{tok}}[s_t]
+ \mathbf{E}^{\mathrm{lvl}}[k_t]
+ \mathbf{E}^{\mathrm{ori}}[o_t]
+ \mathbf{E}^{\mathrm{pos}}[t]
\right),
\end{equation}

where $\operatorname{LN}(\cdot)$ is the layer normalization, $\widetilde{\mathbf{E}}^{\mathrm{tok}}[s_t]$ is the boundary-aware simplex embedding obtained by summing the identity embedding of $s_t$ to a learnable scalar multiple of the mean boundary embeddings, $\mathbf{E}^{\mathrm{lvl}}[k_t]$ encodes dimension $k_t$, $\mathbf{E}^{\mathrm{ori}}[o_t]$ encodes the orientation sign, $o_t$, and $\mathbf{E}^{\mathrm{pos}}[t]$ provides absolute position information at step $t$ supplemented by rotary position embeddings (RoPE) in attention~\cite{su2023roformer}. The sequence $\mathbf{H}^{(0)}=(\mathbf{z}_1,\dots,\mathbf{z}_T)$ of length $T$ is then passed to the walk transformer, which contextualizes each token by modeling dependencies along the simplicial walk.
\paragraph{Walk Transformer.} 
The sampled simplex walks are encoded with a pre-normalized transformer encoder. Given hidden states, \(\mathbf H^{(\ell-1)}\), each layer applies self-attention and a feed-forward block with residual connections such that
\begin{align}
  \mathbf{U}^{(\ell)} &= \mathbf{H}^{(\ell-1)}
    + \mathrm{Attn}\bigl(\mathrm{RMSNorm}(\mathbf{H}^{(\ell-1)})\bigr),\\
  \mathbf{H}^{(\ell)} &= \mathbf{U}^{(\ell)}
    + \mathrm{SwiGLU}\bigl(\mathrm{RMSNorm}(\mathbf{U}^{(\ell)})\bigr).
\end{align}
For a simplex $s$, its contextual walk representation is obtained by averaging the final hidden states, $\mathbf{h}_t = \mathbf{H}^{(L)}_t,$ over all positions \(t\) where \(s\) appears, i.e.,  for $\mathcal{T}(s)=\{t : s_t=s\},
$
$\bar{\mathbf{h}}^{(s)}
=
\frac{1}{|\mathcal{T}(s)|}
\sum_{t\in\mathcal{T}(s)} \mathbf{h}_t.$
\paragraph{Training Objectives}

\subparagraph{Pretraining (SGNS).}
Following the skip-gram formulation of node2vec \cite{grover2016node2vec}, SLM is trained on simplicial walks using a level-wise skip-gram negative-sampling (SGNS) objective. For each simplex level, \(k,\) the center simplex, \(s_t\), is represented by its contextual state, \(\mathbf{h}_t\). Positive pairs are defined by co-occurrence within the walk window of $s_t$ (see Fig. \ref{fig:slm-arch}), while negative samples are drawn uniformly from simplices at the same simplex level. Positive and negative context targets are looked up in a separate output embedding table, \(\mathbf{E}^{\mathrm{ctx}}\).

The level-wise losses are combined with dataset-specific weights $\beta_k$ chosen to balance gradient contributions across levels (see Table~\ref{tab:sgns-config}), and a small alignment term keeps contextual walk states close to their corresponding simplex identity embeddings:
\begin{equation}\label{eq:SGNS}
\mathcal{L}_{\mathrm{model}}
=
\sum_{k=0}^{k_{max}} \beta_k\mathcal{L}_k
+
\lambda_{\mathrm{align}}\mathcal{L}_{\mathrm{align}} .
\end{equation}
Full expression, sampling and hyperparameter details are given in Appendix~\ref{app:sgns_obj}.

\subparagraph{Autoregressive (Causal).}
For sequence-level diagnostics, we also employ a causal next-simplex objective that minimizes cross-entropy loss for predicting the next simplex in a walk given a fixed-length context window. The autoregressive SLM uses the same architecture as the pretraining encoder (Section~\ref{sec:model}), but with causal attention masking applied to prevent the model from attending to future positions. This objective is used in standalone training on held-out level-$k$ walks ($k \in \{1,2\}$) to test whether SLM captures higher-order transition structure, as described in Section~\ref{sec:ar-eval}. The model shares the same token representation, vocabulary, and boundary-aware embeddings as the encoder but is trained separately on the next-token prediction task rather than the skip-gram objective.

\section{Experiments}\label{sec:experiments}

We provide scripts for data preparation, training, and evaluation at\newline
\url{https://github.com/Layal-Bou-Hamdan/SLM}.

\paragraph{Datasets.} We use ten datasets. The WebKB graphs (Texas, Cornell, Wisconsin), Chameleon, Coauthor-CS, Coauthor-Physics, Amazon-Photo, and Amazon-Computers are lifted to simplicial complexes by clique expansion. Nodes, edges, and triangles define the active simplex levels \(k=0,1,2\), while higher-dimensional cofaces are retained when needed to construct upper adjacency for the top active walk level. Cora-CA provides directly observed higher-order interactions, with each publication defining a multi-author hyperedge. Contact-HS provides group interactions derived from simultaneous face-to-face proximity measurements. See Appendix~\ref{app:configs} for dataset details and dataset-specific training settings.

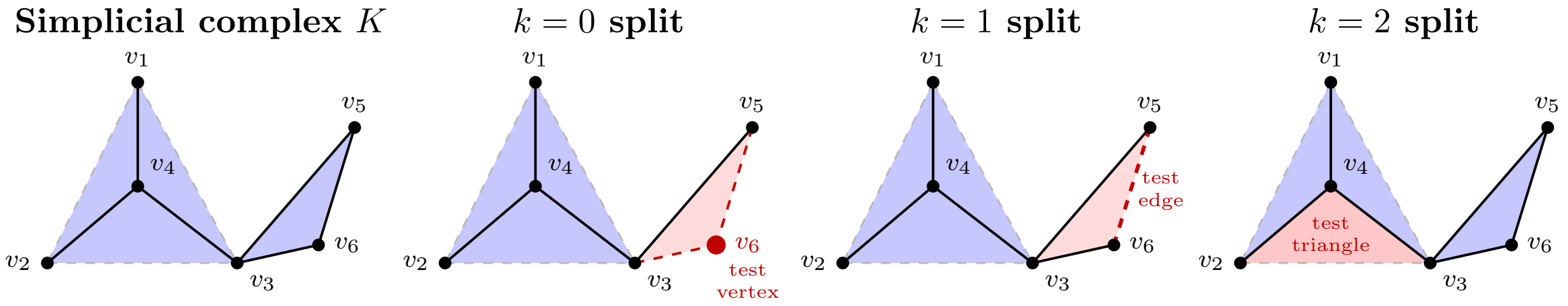
\begin{figure*}[ht]
\centering
\resizebox{\textwidth}{!}{%
\begin{tikzpicture}[semithick, font=\scriptsize]

\begin{scope}[xshift=0cm]

  \node[font=\bfseries] at (0.7,2.65) {Simplicial complex $K$};

  \coordinate (v1) at (0,2.0);
  \coordinate (v2) at (-1,0);
  \coordinate (v3) at (1.1,0);
  \coordinate (v4) at (0,0.85);
  \coordinate (v5) at (2.4,1.5);
  \coordinate (v6) at (2,0.2);

  \fill[gray!15] (v1)--(v2)--(v3)--cycle;
  \fill[blue!22] (v1)--(v2)--(v4)--cycle;
  \fill[blue!22] (v1)--(v3)--(v4)--cycle;
  \fill[blue!22] (v2)--(v3)--(v4)--cycle;

  \fill[blue!22] (v3)--(v5)--(v6)--cycle;

  \draw[gray!55,dashed,semithick]
    (v1)--(v2) (v2)--(v3) (v1)--(v3);

  \draw[black,thick]
    (v1)--(v4) (v2)--(v4) (v3)--(v4);

  \draw[black,thick]
    (v3)--(v5) (v5)--(v6) (v3)--(v6);

  \foreach \v in {v1,v2,v3,v4,v5,v6}
    \fill[black] (\v) circle (2pt);

  \node[above=1pt]       at (v1) {$v_1$};
  \node[left=1pt]        at (v2) {$v_2$};
  \node[below right=0pt] at (v3) {$v_3$};
  \node[above right=0pt] at (v4) {$v_4$};
  \node[above=1pt]       at (v5) {$v_5$};
  \node[right=1pt]       at (v6) {$v_6$};

\end{scope}

\begin{scope}[xshift=4.4cm]

  \node[font=\bfseries] at (0.7,2.65) {$k=0$ split};

  \coordinate (v1) at (0,2.0);
  \coordinate (v2) at (-1,0);
  \coordinate (v3) at (1.1,0);
  \coordinate (v4) at (0,0.85);
  \coordinate (v5) at (2.4,1.5);
  \coordinate (v6) at (2,0.2);

  \fill[gray!15] (v1)--(v2)--(v3)--cycle;
  \fill[blue!22] (v1)--(v2)--(v4)--cycle;
  \fill[blue!22] (v1)--(v3)--(v4)--cycle;
  \fill[blue!22] (v2)--(v3)--(v4)--cycle;

  \draw[gray!55,dashed,semithick]
    (v1)--(v2) (v2)--(v3) (v1)--(v3);

  \draw[black,thick]
    (v1)--(v4) (v2)--(v4) (v3)--(v4);

  \fill[red!14] (v3)--(v5)--(v6)--cycle;

  \draw[black,thick] (v3)--(v5);

  \draw[red!75!black,dashed,thick]
    (v3)--(v6) (v5)--(v6);

  \foreach \v in {v1,v2,v3,v4,v5}
    \fill[black] (\v) circle (2pt);

  \fill[red!75!black] (v6) circle (3pt);

  \node[above=1pt]       at (v1) {$v_1$};
  \node[left=1pt]        at (v2) {$v_2$};
  \node[below right=0pt] at (v3) {$v_3$};
  \node[above right=0pt] at (v4) {$v_4$};
  \node[above=1pt]       at (v5) {$v_5$};
  \node[right=2pt,text=red!75!black] at (v6) {$v_6$};

  \node[font=\tiny,text=red!75!black,align=center]
    at (2.35,-0.20) {test\\vertex};

\end{scope}

\begin{scope}[xshift=8.8cm]

  \node[font=\bfseries] at (0.7,2.65) {$k=1$ split};

  \coordinate (v1) at (0,2.0);
  \coordinate (v2) at (-1,0);
  \coordinate (v3) at (1.1,0);
  \coordinate (v4) at (0,0.85);
  \coordinate (v5) at (2.4,1.5);
  \coordinate (v6) at (2,0.2);

  \fill[gray!15] (v1)--(v2)--(v3)--cycle;
  \fill[blue!22] (v1)--(v2)--(v4)--cycle;
  \fill[blue!22] (v1)--(v3)--(v4)--cycle;
  \fill[blue!22] (v2)--(v3)--(v4)--cycle;

  \draw[gray!55,dashed,semithick]
    (v1)--(v2) (v2)--(v3) (v1)--(v3);

  \draw[black,thick]
    (v1)--(v4) (v2)--(v4) (v3)--(v4);

  \fill[red!14] (v3)--(v5)--(v6)--cycle;

  \draw[black,thick]
    (v3)--(v5) (v3)--(v6);

  \draw[red!75!black,very thick,dashed]
    (v5)--(v6);

  \foreach \v in {v1,v2,v3,v4,v5,v6}
    \fill[black] (\v) circle (2pt);

  \node[above=1pt]       at (v1) {$v_1$};
  \node[left=1pt]        at (v2) {$v_2$};
  \node[below right=0pt] at (v3) {$v_3$};
  \node[above right=0pt] at (v4) {$v_4$};
  \node[above=1pt]       at (v5) {$v_5$};
  \node[right=1pt]       at (v6) {$v_6$};

  \node[font=\tiny,text=red!75!black,align=center]
    at (2.52,0.80) {test\\edge};

\end{scope}

\begin{scope}[xshift=13.2cm]

  \node[font=\bfseries] at (0.7,2.65) {$k=2$ split};

  \coordinate (v1) at (0,2.0);
  \coordinate (v2) at (-1,0);
  \coordinate (v3) at (1.1,0);
  \coordinate (v4) at (0,0.85);
  \coordinate (v5) at (2.4,1.5);
  \coordinate (v6) at (2,0.2);

  \fill[blue!22] (v1)--(v2)--(v4)--cycle;
  \fill[blue!22] (v1)--(v3)--(v4)--cycle;

  \fill[red!22] (v2)--(v3)--(v4)--cycle;

  \draw[gray!55,dashed,semithick]
    (v1)--(v2) (v2)--(v3) (v1)--(v3);

  \draw[black,thick]
    (v1)--(v4) (v2)--(v4) (v3)--(v4);

  \fill[blue!22] (v3)--(v5)--(v6)--cycle;

  \draw[black,thick]
    (v3)--(v5) (v5)--(v6) (v3)--(v6);

  \foreach \v in {v1,v2,v3,v4,v5,v6}
    \fill[black] (\v) circle (2pt);

  \node[above=1pt]       at (v1) {$v_1$};
  \node[left=1pt]        at (v2) {$v_2$};
  \node[below right=0pt] at (v3) {$v_3$};
  \node[above right=0pt] at (v4) {$v_4$};
  \node[above=1pt]       at (v5) {$v_5$};
  \node[right=1pt]       at (v6) {$v_6$};

  \node[font=\tiny,text=red!75!black,align=center]
    at (0,0.30) {test\\triangle};

\end{scope}

\end{tikzpicture}%
}

\caption{\footnotesize
Train-test splits for an example simplicial complex \(K\).
Red marks the held-out target simplex and its incident higher-dimensional
cofaces removed to prevent topological leakage; blue denotes retained
higher-order structure. Lower-dimensional boundary faces of the held-out
simplex are retained.
}
\label{fig:simplex-splits}
\end{figure*}

\paragraph{Pretraining.} We train SLM on a training complex constructed from the observed training simplices. The SLM is trained using the objective in Eq.~\eqref{eq:SGNS} over simplex levels $k=0,1,2$. Checkpoint selection for SLM pretraining uses validation walks sampled from the same training complex, and the checkpoint with the lowest validation loss is retained. All models use the common configuration listed in Appendix Table~\ref{tab:train}.
For held-out simplex prediction, we partition the target simplices into training, validation, and test sets using an $85\%/5\%/10\%$ split. The training complex is constructed from the training target simplices and all lower-dimensional faces needed for simplicial closure. Validation and test simplices are treated as held-out positives and are removed from the training complex, while their lower-dimensional boundary faces are retained. To avoid topological leakage, any higher-dimensional cofaces incident to held-out simplices are also removed before training. Figure~\ref{fig:simplex-splits} illustrates the three split variants.

\paragraph{Evaluation Tasks.}
We evaluate SLM on structure-only representation-learning tasks, including link prediction, node classification, and sequence-level next-simplex prediction. We average link prediction, node classification, and autoregressive results over seeds 42--51. We use no node attributes. For reporting, the best and, when shown, second-best results are highlighted in \best{orange} and \second{blue}, respectively.

\paragraph{Link Prediction.}
Following the held-out simplex protocol above, link prediction uses edges as the target simplices. Held-out validation and test edges are used as positive examples, and an equal number of negative examples are sampled uniformly from vertex pairs $(i,j)$ with $i \neq j$ that are not known edges. For validation and test evaluation, all positive edges from the training, validation, and test splits are excluded from the negative pool.

Candidate simplex pairs are scored using the dot product of their L2-normalized contextual embeddings, without training an additional link-prediction classifier. AUC is reported on the held-out test split. We compare against classical local heuristics, including Common-Cofaces, Jaccard, and Adamic-Adar. Jaccard and Adamic-Adar are standard link-prediction scores \cite{libennowell2007linkprediction,adamic2003friends}, while Common-Cofaces is the simplicial analogue of upper-adjacency relations used in simplicial learning \cite{hacker2020ksimplex2vec}. We also compare against embedding-based methods, including Node2Vec \cite{grover2016node2vec}, $k$-simplex2vec \cite{hacker2020ksimplex2vec}, and GAE \cite{kipf2016gae}.

Table~\ref{tab:lp-auc-app2} reports structure-only link prediction. SLM gains are especially pronounced on the WebKB graphs, where SLM substantially improves over $k$-simplex2vec and classical similarity heuristics. On Coauthor CS and Coauthor Physics, SLM remains competitive and ranks second overall. In contrast, on Contact-HS, a small and highly dense graph, classical similarity heuristics such as Adamic--Adar achieve the highest AUC. This result suggests that the local neighborhood structure in Contact-HS provides a strong signal for link prediction, reducing the advantage of learned walk-based representations.
\begin{table}[ht]
\centering
\caption{Link prediction. We report AUC, shown as mean~$\pm$~standard deviation.}
\label{tab:lp-auc-app2}
\resizebox{\textwidth}{!}{%
\begin{tabular}{l *{6}{c}|c}
\toprule
Dataset & Common-Cofaces & Jaccard & Adamic--Adar & Node2Vec & GAE & $k$-simplex2vec & \textbf{SLM} \\
\midrule

Texas
& \res{0.5680}{0.0246}
& \res{0.5203}{0.0370}
& \res{0.5891}{0.0213}
& \res{0.5086}{0.0580}
& \res{0.5613}{0.0756}
& \second{\res{0.6918}{0.0530}}
& \best{\res{0.8288}{0.0552}} \\

Cornell
& \res{0.6158}{0.0225}
& \res{0.5833}{0.0357}
& \res{0.6311}{0.0178}
& \res{0.4874}{0.0699}
& \res{0.5720}{0.0686}
& \second{\res{0.6857}{0.0759}}
& \best{\res{0.7742}{0.0363}} \\

Wisconsin
& \res{0.5729}{0.0312}
& \res{0.5500}{0.0378}
& \res{0.5867}{0.0271}
& \res{0.5552}{0.0513}
& \res{0.5588}{0.0875}
& \second{\res{0.7871}{0.0554}}
& \best{\res{0.8418}{0.0486}} \\

Chameleon
& \res{0.9337}{0.0013}
& \res{0.8875}{0.0027}
& \res{0.9391}{0.0013}
& \res{0.8270}{0.0047}
& \res{0.9630}{0.0019}
& \second{\res{0.9777}{0.0018}}
& \best{\res{0.9822}{0.0011}} \\

Amazon Photo
& \res{0.9673}{0.0006}
& \res{0.9605}{0.0008}
& \second{\res{0.9704}{0.0005}}
& \res{0.9378}{0.0014}
& \res{0.9414}{0.0016}
& \res{0.9653}{0.0017}
& \best{\res{0.9823}{0.0004}} \\

Amazon Computers
& \res{0.9641}{0.0003}
& \res{0.9535}{0.0004}
& \second{\res{0.9685}{0.0003}}
& \res{0.9583}{0.0007}
& \res{0.9316}{0.0021}
& \res{0.9254}{0.0055}
& \best{\res{0.9770}{0.0004}} \\

Coauthor CS
& \res{0.9031}{0.0003}
& \res{0.9031}{0.0003}
& \res{0.9034}{0.0002}
& \best{\res{0.9617}{0.0011}}
& \res{0.8478}{0.0019}
& \res{0.9143}{0.0018}
& \second{\res{0.9502}{0.0008}} \\

Coauthor Physics
& \res{0.9576}{0.0001}
& \res{0.9576}{0.0001}
& \res{0.9579}{0.0000}
& \best{\res{0.9841}{0.0002}}
& \res{0.8908}{0.0011}
& \res{0.9119}{0.0018}
& \second{\res{0.9661}{0.0003}} \\

Cora-CA
& \res{0.9881}{0.0002}
& \res{0.9883}{0.0001}
& \second{\res{0.9884}{0.0001}}
& \res{0.8607}{0.0065}
& \res{0.9791}{0.0006}
& \res{0.9674}{0.0015}
& \best{\res{0.9914}{0.0002}} \\

Contact-HS
& \second{\res{0.9263}{0.0046}}
& \res{0.9255}{0.0041}
& \best{\res{0.9286}{0.0045}}
& \res{0.5287}{0.0134}
& {\res{0.9158}{0.0042}}
& \res{0.8716}{0.0058}
& \res{0.8891}{0.0059} \\

\bottomrule
\end{tabular}%
}
\end{table}
\paragraph{Node Classification.}
For node classification, we evaluate fixed node embeddings with a linear probe on the nine datasets with available node labels. 
Labeled nodes are randomly split into \(60\%/20\%/20\%\) training, validation, and test sets, and the probe is trained only on training-node labels. Macro-F1 is reported on the held-out test nodes. This setup measures representation quality with minimal classifier capacity. Table~\ref{tab:nc-f1-linear} reports structure-only node classification results. SLM achieves the highest macro-F1 on seven of the nine datasets, with particularly pronounced gains on Chameleon and Cora-CA. On the Coauthor datasets, Node2Vec achieves higher macro-F1 than SLM, with SLM ranking second on Coauthor CS and third on Coauthor Physics.
\begin{table}[ht]
\centering
\caption{Node classification with a linear probe. We report macro-F1, shown as mean~$\pm$~standard deviation.}
\label{tab:nc-f1-linear}
\resizebox{0.65\textwidth}{!}{%
\begin{tabular}{l *{3}{c} | c}
\toprule
Dataset & Node2Vec & GAE & $k$-simplex2vec & \textbf{SLM} \\
\midrule

Texas
& \res{0.1885}{0.0570}
& \second{\res{0.2223}{0.0447}}
& \res{0.2024}{0.0483}
& \best{\res{0.2334}{0.0597}} \\

Cornell
& \res{0.1754}{0.0467}
& \second{\res{0.1782}{0.0346}}
& \res{0.1698}{0.0403}
& \best{\res{0.2286}{0.0345}} \\

Wisconsin
& \res{0.1833}{0.0559}
& \second{\res{0.1895}{0.0566}}
& \res{0.1824}{0.0390}
& \best{\res{0.2565}{0.0714}} \\

Chameleon
& \res{0.2595}{0.0188}
& \res{0.0744}{0.0059}
& \second{\res{0.3712}{0.0148}}
& \best{\res{0.4955}{0.0181}} \\

Amazon Photo
& \res{0.8223}{0.0090}
& \res{0.0512}{0.0016}
& \second{\res{0.8315}{0.0075}}
& \best{\res{0.8958}{0.0101}} \\

Amazon Computers
& \second{\res{0.8434}{0.0070}}
& \res{0.0543}{0.0008}
& \res{0.7907}{0.0099}
& \best{\res{0.8745}{0.0101}} \\

Coauthor CS
& \best{\res{0.8307}{0.0081}}
& \res{0.0245}{0.0004}
& \res{0.7533}{0.0093}
& \second{\res{0.8243}{0.0060}} \\

Coauthor Physics
& \best{\res{0.9164}{0.0022}}
& \res{0.1344}{0.0006}
& \second{\res{0.8535}{0.0040}}
& \res{0.8511}{0.0089} \\

Cora-CA
& \res{0.2880}{0.0212}
& \res{0.3003}{0.0355}
& \second{\res{0.4048}{0.0288}}
& \best{\res{0.5465}{0.0195} } \\

\bottomrule
\end{tabular}%
}
\end{table}
\paragraph{Empirical diagnostic.}\label{emp}
We test the prediction gap in Proposition~\ref{prop:main-bayes} by comparing the full \(k\)-simplex walk with a modified walk that sets \(\mathbf{B}_{k+1}=\mathbf{0}\), while keeping all lower-incidence data and simplex weights fixed. For \(k\in\{1,2\}\), we fit smoothed empirical one-step transition laws and evaluate both predictors on held-out transitions from the full walk. We report $\Delta_{\mathrm{up}}^{(k)}
=
\mathrm{NLL}_{\mathrm{mod}}
-
\mathrm{NLL}_{\mathrm{full}}.$ A positive value indicates that upper-incidence information improves prediction.

Across ten datasets and both \(k=1\) and \(k=2\), \(\Delta_{\mathrm{up}}^{(k)}\) is positive in all \(20\) cases, with the largest gaps occurring on the well-sampled WebKB state spaces. Thus, the full walk consistently predicts held-out full-walk transitions better than the modified walk. Full protocol details and numerical results are given in Appendix~\ref{app:upper-incidence-gap}.

Consistent with Proposition~\ref{prop:main-bayes}, removing upper-incidence information degrades one-step prediction of the full walk across all evaluated datasets and simplex levels. The diagnostic therefore supports the theoretical conclusion that representations depending only on \(\mathcal{D}_{\le k}(K)\), the lower-incidence data up to level \(k\) in Eq.~\eqref{eq:dk}, can discard information relevant to next-simplex prediction.

The one-step diagnostic compares empirical transition laws with and without upper incidence. The autoregressive evaluation instead measures how well a model ranks the next simplex given a finite history. Neither experiment directly estimates the Bayes-optimal gap.

\paragraph{Ablations.}
We ablate three components of SLM that directly determine how simplicial structure enters the model: boundary-aware token embeddings, orientation embeddings, and the lifted Hodge walk. These ablations isolate the contributions of incidence information, orientation information, and topology-aware sequence generation, respectively. Ordinary Walks replaces the Hodge Laplacian-based transitions by  random walks over standard simplicial adjacency. Ablations are run for link prediction and node classification; we do not repeat the full ablation suite for autoregressive next-simplex prediction because of the substantially higher computational cost of training separate causal models for each variant~\ref{app:ablations}. The components help most where a task is not saturated. On the WebKB graphs, the full model improves link-prediction AUC by 5.0--9.4 points over the best ablation, and on Chameleon, Amazon Photo, Amazon Computers, and Coauthor CS it improves node-classification macro-F1 by 4.2--6.5 points. Where an ablation scores higher, the full model is at most 0.7 AUC points behind on link prediction and within one standard deviation on node classification. We therefore use the full model with a single configuration on all datasets rather than selecting components per dataset.

\paragraph{Autoregressive experiment.}\label{sec:ar-eval}
We evaluate autoregressive variants as sequence-level diagnostics, not separate link-prediction models, to test whether SLM captures higher-order transition structure in simplex walks. We also train a separate autoregressive SLM model with a causal next-simplex objective on level-$k$ walks, $k\in\{1,2\}$. Given a context length \(c=32\), the model predicts the next simplex. Training uses only walks from the pruned training complex, with held-out validation sequences used only for model selection. We compare against a GRU and a standard transformer. 

For each query, the true next simplex is ranked against 50 negative level-\(k\) candidates, with \(75\%\) sampled from the 256 most frequent training simplices and the rest from the level-\(k\) vocabulary. The models use matched training settings where applicable, including hidden dimension 256, dropout 0.2, learning rate $3\times10^{-4}$, cosine LR schedule with 100-step warmup, and early stopping on validation loss (patience 15 epochs). The transformer-based models use six layers and eight attention heads. We run ten seeds, 42--51, and report MRR as the primary metric, with AUC as a complementary metric in Appendix~\ref{app:ar-eval}.

Table~\ref{tab:ar-mrr} shows that SLM achieves the strongest overall autoregressive performance, attaining the highest MRR on nine of ten datasets for $k=1$ and seven of ten datasets for $k=2$. On the small WebKB complexes, the differences among the neural models are generally modest, whereas SLM shows more pronounced gains on Chameleon at $k=2$ and on the larger Amazon and Coauthor complexes. These results suggest that incorporating simplicial structure into the sequence model provides useful structural information for predicting higher-order transitions in simplex walks.

\begin{table*}[ht]
\centering
\small
\caption{%
  AR next-simplex prediction MRR.
  Ten-seed mean~$\pm$~std (seeds 42--51), context length $c{=}32$,
  50 negatives per query (75\% frequent).
}
\label{tab:ar-mrr}
\resizebox{\textwidth}{!}{%
\begin{tabular}{lccc@{\hspace{1.5em}}ccc}
\toprule
& \multicolumn{3}{c}{$k=1$ edge-level walks}
& \multicolumn{3}{c}{$k=2$ triangle-level walks} \\
\cmidrule(lr){2-4}
\cmidrule(lr){5-7}
Dataset
& GRU & Standard Transformer & \textbf{SLM}
& GRU & Standard Transformer & \textbf{SLM} \\
\midrule

Texas
& \res{0.5159}{0.0059}
& \res{0.5205}{0.0070}
& \best{\res{0.5278}{0.0107}}
& \best{\res{0.5787}{0.0112}}
& \res{0.5728}{0.0113}
& \res{0.5749}{0.0140} \\

Cornell
& \res{0.5198}{0.0122}
& \res{0.5306}{0.0144}
& \best{\res{0.5426}{0.0128}}
& \res{0.5936}{0.0115}
& \best{\res{0.5947}{0.0130}}
& \res{0.5944}{0.0130} \\

Wisconsin
& \res{0.5033}{0.0083}
& \res{0.5309}{0.0076}
& \best{\res{0.5607}{0.0062}}
& \res{0.6401}{0.0092}
& \res{0.6370}{0.0093}
& \best{\res{0.6435}{0.0099}} \\

Chameleon
& \res{0.5016}{0.0074}
& \best{\res{0.6808}{0.0113}}
& \res{0.6679}{0.0093}
& \res{0.1926}{0.0026}
& \res{0.2178}{0.0063}
& \best{\res{0.7667}{0.0063}} \\

Amazon Photo
& \res{0.5060}{0.0079}
& \res{0.6078}{0.0059}
& \best{\res{0.7371}{0.0045}}
& \res{0.3179}{0.0078}
& \res{0.2266}{0.0043}
& \best{\res{0.7664}{0.0128}} \\

Amazon Computers
& \res{0.4260}{0.0046}
& \res{0.5941}{0.0089}
& \best{\res{0.7191}{0.0066}}
& \res{0.1204}{0.0037}
& \res{0.1402}{0.0076}
& \best{\res{0.7581}{0.0082}} \\

Coauthor CS
& \res{0.6809}{0.0071}
& \res{0.7471}{0.0075}
& \best{\res{0.7627}{0.0078}}
& \res{0.7510}{0.0103}
& \best{\res{0.7658}{0.0078}}
& \res{0.7654}{0.0087} \\

Coauthor Physics
& \res{0.4286}{0.0067}
& \res{0.7486}{0.0083}
& \best{\res{0.7720}{0.0078}}
& \res{0.4975}{0.0092}
& \res{0.6091}{0.0103}
& \best{\res{0.7714}{0.0092}} \\

Cora-CA
& \res{0.7041}{0.0082}
& \res{0.7366}{0.0108}
& \best{\res{0.7517}{0.0094}}
& \res{0.5775}{0.0084}
& \res{0.7381}{0.0082}
& \best{\res{0.7696}{0.0072}} \\

Contact-HS
& \res{0.3040}{0.0117}
& \res{0.5808}{0.0090}
& \best{\res{0.6258}{0.0102}}
& \res{0.6838}{0.0113}
& \res{0.7252}{0.0122}
& \best{\res{0.7375}{0.0094}} \\

\bottomrule
\end{tabular}%
}
\end{table*}

\section{Conclusion and Limitations}\label{sec:limitation}

We introduced the Simplicial Language Model (SLM), a transformer-based framework for learning contextual simplex representations from topology-aware walks. Its key technical component is a lifted Markov kernel that realizes the signed Hodge $k$-Laplacian as a valid local stochastic process over oriented simplices, then marginalizes this process to sample trajectories on the underlying complex. Empirically, SLM achieves competitive or improved performance relative to classical, embedding-based, and sequence-model baselines across structure-only link prediction, node classification, and next-simplex prediction. The upper-incidence diagnostic provides empirical evidence that coface information carries predictive signal beyond lower-incidence structure alone, supporting explicit topology-aware modeling as a principled inductive bias for transformers on higher-order relational data.

The current work uses structure-only pretraining to isolate the contribution of topological structure and demonstrates that incidence, orientation, and higher-order information alone carry substantial predictive signal. The evaluation includes both simplicial complexes constructed from relational data and datasets with observed multiway interactions, providing complementary settings for studying topology-aware sequence learning. Several directions follow naturally. Extending the evaluation to additional higher-order domains with different structural and semantic characteristics would help characterize when simplicial and upper-incidence information provide the greatest benefit. Incorporating node, edge, or simplex attributes into the token representation is architecturally straightforward and would enable supervised fine-tuning across richer tasks. Developing inductive simplex encoders would enable generalization to unseen simplices and evolving complexes, extending SLM beyond fixed transductive vocabularies. Walk sampling is parallelizable, and importance-weighted coverage of rare simplices offers a direct path to scaling. Together, these directions position SLM as an extensible framework for representation and autoregressive sequence modeling on higher-order relational data.

\section*{Acknowledgments}
This work was supported in part by the Army Research Laboratory under Cooperative Agreement No.~W911NF2120186 and STRONG ARL Cooperative Agreement No.~W911NF-22-2-0139, and by the National Science Foundation under grant DRL-2314155.

\clearpage

\bibliographystyle{plain}
\bibliography{references}

\clearpage
\appendix
\section{Explicit calculation for Proposition~1}\label{app:prop1-calculation}
Let
\[
a:=\left\lceil\frac{k+1}{2}\right\rceil,
\qquad
b:=\left\lfloor\frac{k+1}{2}\right\rfloor+1.
\]
For
\[
\sigma_i=[v_0,\ldots,\widehat v_i,\ldots,v_{k+1}],
\]
the common \((k-1)\)-face of \(\sigma_0\) and \(\sigma_j\) is
\[
\tau_{0j}=[v_1,\ldots,\widehat v_j,\ldots,v_{k+1}],
\]
and the induced orientations satisfy
\[
(B_k)_{\tau_{0j},\sigma_0}=(-1)^{j-1},
\qquad
(B_k)_{\tau_{0j},\sigma_j}=1.
\]
Hence the shared face is positive in both simplices exactly for odd \(j\), of which there are \(a\).

Using
\[
w_k(\sigma_i)=k+2,
\qquad
w_{k-1}(\tau)=2(k+1)(k+2),
\]
set
\[
c:=\frac{1}{2(k+1)(k+2)}.
\]
Then the \(\sigma_0\)-column of the normalized downward scores is
\[
P(M_{k,\downarrow}^{(-,+)})_{\sigma_0,\sigma_0}
=\frac12,
\qquad
P(M_{k,\downarrow}^{(-,+)})_{\sigma_j,\sigma_0}
=\frac{1}{2a}
\quad (j\ \text{odd}),
\]
while
\[
P(M_{k,\downarrow}^{(+,-)})_{\sigma_0,\sigma_0}=1
\]
and its off-diagonal entries in this column vanish.

Since \(K\) has no upper incidence and \(\alpha_1=\cdots=\alpha_4=\frac14\),
\[
[G_{k,\mathrm{geom}}]_{\sigma_0,\sigma_0}=\frac38,
\qquad
[G_{k,\mathrm{geom}}]_{\sigma_j,\sigma_0}
=\frac{1}{8a}
\quad (j\ \text{odd}),
\]
with total source-column mass \(1/2\). Therefore
\[
p_K^{(\sigma_0)}(\sigma_j)
=
\begin{cases}
\dfrac{1}{4a}, & j\text{ odd},\\[1mm]
0, & j\text{ even}.
\end{cases}
\]
Moreover,
\[
\left|[L_{k,\downarrow}]_{\sigma_j,\sigma_0}\right|
=
\frac{1}{2(k+1)},
\qquad j\ge1,
\]
so the absolute Hodge terms for \(\sigma_1\) and \(\sigma_2\) are equal.
Since \(\|[L_k]_{:,\sigma_0}\|_1=1\), Eq.~\eqref{eq:engine} gives
\[
\rho_{\sigma_0}=\frac14.
\]
Hence, from Eq.~\eqref{eq:qlaw},
\[
q_K(\sigma_1\mid\sigma_0)-q_K(\sigma_2\mid\sigma_0)
=
2\rho_{\sigma_0}\frac{1}{4a}
=
\frac{1}{8a}.
\]

For \(K'\), let
\[
\eta=[v_0,\ldots,v_{k+1}]
\]
be the unique \((k+1)\)-simplex. Since
\[
\partial\eta=\sum_{i=0}^{k+1}(-1)^i\sigma_i,
\]
the positive-incidence class
\[
\{\sigma_0,\sigma_2,\sigma_4,\ldots\}
\]
has cardinality \(b\). Thus
\[
P(M_{k,\uparrow}^{(+,-)})_{\sigma_j,\sigma_0}
=
\frac1b,
\qquad j=0,2,4,\ldots,
\]
while the complementary upward score does not contribute to the \(\sigma_0\)-column. Therefore
\[
[G'_{k,\mathrm{geom}}]_{\sigma_1,\sigma_0}
=
\frac{1}{8a},
\qquad
[G'_{k,\mathrm{geom}}]_{\sigma_2,\sigma_0}
=
\frac{1}{4b}.
\]
The total source-column mass is \(3/4\), so
\[
p_{K'}^{(\sigma_0)}(\sigma_1)=\frac{1}{6a},
\qquad
p_{K'}^{(\sigma_0)}(\sigma_2)=\frac{1}{3b}.
\]
Again the absolute Hodge contributions are equal and \(\rho_{\sigma_0}=1/4\). Hence
\[
q_{K'}(\sigma_1\mid\sigma_0)-q_{K'}(\sigma_2\mid\sigma_0)
=
\frac12
\left(
\frac{1}{6a}-\frac{1}{3b}
\right)
=
\frac{b-2a}{12ab}.
\]
Substituting
\[
a=\left\lceil\frac{k+1}{2}\right\rceil,
\qquad
b=\left\lfloor\frac{k+1}{2}\right\rfloor+1
\]
gives
\[
q_{K'}(\sigma_1\mid\sigma_0)-q_{K'}(\sigma_2\mid\sigma_0)
=
\frac{
\left\lfloor (k+1)/2\right\rfloor+1
-
2\left\lceil (k+1)/2\right\rceil
}{
12
\left\lceil (k+1)/2\right\rceil
\left(
\left\lfloor (k+1)/2\right\rfloor+1
\right)
}
\le0.
\]
Thus
\[
q_K(\cdot\mid\sigma_0)\neq q_{K'}(\cdot\mid\sigma_0).
\]

\section{Training Objective and Transformer}\label{app:sgns_obj}
\paragraph{Training objective.} Let \(\mathcal{C}_k=\{t:k_t=k\}\) denote the set of center positions at level \(k,\) and let \(\mathcal{P}(t)\) denote the positive context positions within a sliding window of half-width \(w.\) For each center \(t\in\mathcal{C}_k,\) we draw \(N_{\mathrm{neg}}\) negative samples from the same simplex level \(k.\) The level-\(k\) loss is
\begin{equation*}
\mathcal{L}_k
=
-\frac{1}{\sum_{t\in\mathcal{C}_k}|\mathcal{P}(t)|}
\sum_{t\in\mathcal{C}_k}
\sum_{j\in\mathcal{P}(t)}
\left[
\log\sigma\!\left(\mathbf{h}_t^\top \mathbf{E}^{\mathrm{ctx}}[s_j]\right)
+
\sum_{n=1}^{N_{\mathrm{neg}}}
\log\sigma\!\left(
-\mathbf{h}_t^\top \mathbf{E}^{\mathrm{ctx}}[s^{-}_{t,j,n}]
\right)
\right],
\end{equation*}
where \(s^{-}_{t,j,n}\) is sampled uniformly from level-\(k\) simplices, and \(\mathbf{E}^{\mathrm{ctx}}\) is a separate context embedding table. The joint objective is
\begin{equation*}
\mathcal{L}_{\mathrm{joint}}
=
\sum_{k=0}^{k_{max}} \beta_k\mathcal{L}_k
\end{equation*}
The weights \(\beta_k\) are chosen per dataset to balance the effective gradient contribution across levels, which scales with \(\beta_k(n_k/n_0).\) For example, datasets with a large triangle-to-edge ratio use a smaller \(\beta_2\) to prevent level-2 simplices from dominating the objective.

We additionally include a walk-to-token alignment loss that keeps contextual walk states close to their corresponding simplex identity embeddings. For level-0 tokens:
\begin{equation*}
\mathcal{L}_{\mathrm{align}}
=
\frac{1}{|\mathcal{A}|}
\sum_{t\in\mathcal{A}}
\left(
1-\cos\!\left(\mathbf{h}_t,\mathbf{E}^{\mathrm{tok}}[s_t]\right)
\right),
\mbox{ where }
\mathcal{A}=\{t:k_t=0\}.
\end{equation*}
The full training objective gives Eq.~\eqref{eq:SGNS} where $\lambda_{\mathrm{align}}=0.01 .$
\paragraph{Transformer implementation details.}
We use pre-normalized residual blocks for stability \cite{Xiong2020onLayer}, with RMSNorm \cite{Zhang2019root}, rotary position embeddings \cite{su2023roformer}, multi-head attention \cite{vaswani2017attention}, and SwiGLU feed-forward layers \cite{shazeer2020gluvariants}.
\section{Supplementary Experiments}\label{app:supp_exp}
\subsection{Datasets}
Texas, Cornell, and Wisconsin are WebKB hyperlink networks derived from university computer-science department webpages, where nodes represent webpages, edges represent hyperlinks, node features are bag-of-words webpage representations, and labels correspond to five webpage categories: student, project, course, staff, and faculty \cite{pei2020geomgcn,pyg}. The WebKB datasets are small and sparse, with only a few hundred edges and relatively few triangles. 

Chameleon is a Wikipedia page-page network used in the Geom-GCN benchmark setting\cite{pei2020geomgcn} where nodes are Wikipedia articles, edges represent links between articles, features indicate informative nouns, and labels correspond to traffic-based webpage categories \cite{pyg,dgl_chameleon,rozemberczki2021multi}. Amazon-Photo and Amazon-Computers are Amazon co-purchase graphs in which nodes are products, edges indicate frequent co-purchase, features are bag-of-words product-review vectors, and labels are product categories \cite{pyg}.  Chameleon and the Amazon co-purchase graphs contain substantially richer higher-order structure, as reflected by their large numbers of $2$-simplices.

Coauthor-CS and Coauthor-Physics are coauthorship networks in which nodes are authors, edges indicate coauthorship, features are paper-keyword vectors, and labels denote the authors' fields of study \cite{pyg}. The Coauthor graphs are much larger in node count. Although they remain sparse relative to the number of possible pairs and triples, they still contain many observed edges and triangles in absolute terms. All datasets are publicly available benchmark datasets used for research purposes, with licenses and terms of use governed by their original sources. Table \ref{tab:datasets} displays the number of simplices of each level, and the features of each dataset.

Cora-CA is a coauthorship hypergraph derived from the Cora corpus, where nodes represent authors and each hyperedge corresponds to the set of authors of a publication \cite{feng2019hypergraph}.

Contact-HS is derived from face-to-face proximity measurements collected using wearable sensors in a high school; nodes represent individuals, and higher-order interactions are constructed as maximal cliques of individuals simultaneously in contact within the same 20-second interval
\cite{mastrandrea2015contact,benson2018simplicial}. 
\begin{table}[ht]
\centering
\caption{Dataset statistics. For the eight clique-lifted datasets, we show counts through dimension 2. Contact-HS and Cora-CA have observed higher-order structure. Here $n_k$ is the number of $k$-simplices in the full complex, and $h$ is edge homophily.}
\label{tab:datasets}
\scriptsize
\begin{tabular}{lrrrrrr}
\toprule
Dataset & $n_0$ & $n_1$ & $n_2$ & Features & Classes & $h$ \\
\midrule
Texas            &    183 &      279 &       67 & 1703 &  5 & 0.11 \\
Wisconsin        &    251 &      450 &      118 & 1703 &  5 & 0.20 \\
Cornell          &    183 &      277 &       59 & 1703 &  5 & 0.30 \\
Chameleon        &  2{,}277 &   31{,}371 &  343{,}066 & 2325 &  5 & 0.23 \\
Coauthor-CS      & 18{,}333 &   81{,}894 &   85{,}799 & 6805 & 15 & 0.81 \\
Amazon-Photo     &  7{,}650 &  119{,}081 &  717{,}400 &  745 &  8 & 0.83 \\
Coauthor-Physics & 34{,}493 &  247{,}962 &  468{,}550 & 8415 &  5 & 0.93 \\
Amazon-Computers & 13{,}752 &  245{,}861 & 1{,}527{,}469 &  767 & 10 & 0.78 \\
\midrule
Contact-HS       &    327 &    5{,}818 &    2{,}370 &  — &  — & — \\
Cora-CA          &  2{,}708 &   14{,}942 &   82{,}475 &  — &  7 & 0.71 \\
\bottomrule
\end{tabular}
\end{table}

\subsection{Pretraining Configuration}
\label{app:configs}
Table \ref{tab:train} shows the common default SLM pretraining configuration used for the \(k\)-simplex embedding runs. The checkpoint with the lowest validation loss is retained. Validation uses every 10th walk sequence from a fixed random-seed split, excluded from training.  The effective batch size is \texttt{btok}\(\times 4\) tokens. For reproducibility, simplex IDs are reordered once before training using the default frequency-based router permutation computed from 300 warmup batches; the resulting permutation is cached and reused for that run.

\begin{table}[ht]
\centering
\small
\caption{SLM pretraining configuration used for \(k\)-simplex embedding runs.}
\label{tab:train}
\resizebox{0.5\columnwidth}{!}{%
\begin{tabular}{ll ll}
\toprule
\multicolumn{2}{c}{\textbf{Architecture}} &
\multicolumn{2}{c}{\textbf{Optimization}} \\
\cmidrule(lr){1-2}
\cmidrule(lr){3-4}
Hidden size \(H\) & 256
& Optimizer & AdamW \\
Decoder layers & 6
& Learning rate & \(3\times 10^{-4}\) \\
Attention heads & 8
& Weight decay & 0.01 \\
Dropout & 0.2
& LR schedule & cosine \\
Gradient accumulation & 4
& Minimum LR & \(10^{-5}\) \\
Epochs & 100
& Warmup steps & 100 \\
Patience & 10
& Gradient clip norm & 1.0 \\
\bottomrule
\end{tabular}%
}
\end{table}

Table~\ref{tab:sgns-config} lists the dataset-specific settings. 

We group datasets by structural density regime using the triangle-to-edge ratio \(n_2/n_1\): sparse (\(n_2/n_1 < 0.5\): Texas, Cornell, Wisconsin, Contact-HS), moderate (\(0.5 \le n_2/n_1 \le 2\): Coauthor CS, Coauthor Physics), and dense (\(n_2/n_1 > 2\): Chameleon, Amazon Photo, Amazon Computers, Cora-CA).

For each dataset, the number of samples generated at a given walk level is proportional to the time the walk spends at that level. Because the walk visits levels roughly uniformly, the effective gradient contribution from level \(k\), relative to level~0, scales approximately as $\beta_k \cdot \frac{\#\widetilde{K}_k}{\#\widetilde{K}_0}.$ Thus, datasets with many higher-order simplices require smaller higher-order loss weights to prevent those terms from dominating training. For dense datasets such as Chameleon and Cora-CA, where \(n_2/n_1 \approx 11\) and \(n_2/n_1 \approx 5.5\) respectively, a larger triangle weight such as \(\beta_2=0.1\) would cause the triangle-level loss to dominate training. We therefore reduce \(\beta_2\) to balance the effective contributions across levels. For sparse webgraphs and Contact-HS, the original setting \(\beta_1=\beta_2=0.1\) remains small enough to act as a higher-order regularizer without overwhelming node-level training.

\begin{table}[ht]
\centering
\small
\caption{Pretraining hyperparameters per dataset.
  \(\beta_0{:}\beta_1{:}\beta_2\) are the level loss weights.
  \textit{seq} is the walk sequence length; \textit{btok} is tokens per
  gradient step before accumulation (\(\times 4\) effective);
  \textit{spe} is steps per epoch.}
\label{tab:sgns-config}
\resizebox{0.6\textwidth}{!}{%
\begin{tabular}{llccccc}
\toprule
Dataset & Regime & \(\beta_0{:}\beta_1{:}\beta_2\)& seq & btok & spe & GPU \\
\midrule
Texas          & sparse   & \(1\!:\!0.1\!:\!0.1\)  &  32 &  512 &  500 & H100 \\
Cornell        & sparse   & \(1\!:\!0.1\!:\!0.1\)  &  32 &  512 &  500 & H100 \\
Wisconsin      & sparse   & \(1\!:\!0.1\!:\!0.1\)  &  32 &  512 &  500 & H100 \\
Contact-HS     & sparse   & \(1\!:\!0.1\!:\!0.1\)  &  32 &  512 &  500 & H100 \\
\midrule
Coauthor CS    & moderate & \(1\!:\!0.2\!:\!0.1\)  &  80 & 2048 & 2000 & H100 \\
Coauthor Phys. & moderate & \(1\!:\!0.15\!:\!0.1\) &  80 & 2048 & 3000 & H100 \\
\midrule
Chameleon      & dense    & \(1\!:\!0.1\!:\!0.01\) & 128 & 2048 & 2000 & V100S \\
Amazon Photo   & dense    & \(1\!:\!0.1\!:\!0.02\) & 128 & 2048 & 3000 & H100 \\
Amazon Comp.   & dense    & \(1\!:\!0.05\!:\!0.01\)& 128 & 2048 & 3000 & H100 \\
Cora-CA        & dense    & \(1\!:\!0.1\!:\!0.02\) & 128 & 2048 & 3000 & H100 \\
\bottomrule
\end{tabular}%
}
\end{table}

\subsection{Random restarts and dead-end handling} 
During walk generation, we use a restart probability of 0.25 to improve exploration. A restart is also triggered when no admissible non-self transition exists. In either case, a new starting simplex is sampled at the same dimension (k), with its orientation reinitialized. A dedicated \verb|RESET| token with a learned embedding marks the beginning of the new walk segment. The token allows the transformer to identify restart boundaries, although attention and skip-gram context windows are not explicitly restricted across these boundaries. Restarts are part of the practical sequence-generation procedure and do not modify the theoretical Hodge-realizing Markov kernel.
\subsection{Training and evaluation splits}
For held-out simplex prediction, we use an 85\%/5\%/10\% train/validation/test split of target simplices, removing held-out simplices and their incident higher-dimensional cofaces from the training complex. Representation pretraining uses walks generated from this training complex, with a separate 90\%/10\% training/validation split of walk sequences for checkpoint selection. For autoregressive next-simplex prediction, walk sequences are partitioned into 80\% training, 10\% validation, and 10\% testing using deterministic hash buckets. For node classification, frozen embeddings are evaluated using a separate 60\%/20\%/20\% split of labeled nodes.
\subsection{Wall-Clock Times}
\label{app:wallclock}
For a sequence of \(T\) simplex tokens with hidden dimension \(H\), each Transformer layer has self-attention complexity \(O(T^2H + TH^2)\), where the first term corresponds to attention and the second to feed-forward projections. Table~\ref{tab:wallclock} reports observed wall-clock times for each stage and dataset. Pretraining and AR fine-tune times are measured from the first log entry to training termination (early stopping) and reported in hours. Link prediction and node classification evaluation completed in
under 15 minutes per dataset on the same hardware. AR fine-tuning used the same GPU as pretraining.
\begin{table}[ht]
\centering
\small
\caption{%
  Wall-clock times in hours per dataset (total, to early stopping).
  AR Eval shows total 10-seed next-simplex prediction inference time.
}
\label{tab:wallclock}
\setlength{\tabcolsep}{4pt}
\resizebox{0.6\textwidth}{!}{%
\begin{tabular}{l ccc cc cc}
\toprule
\multirow{2}{*}{Dataset}
  & \multicolumn{3}{c}{Pretraining (h)}
  & \multicolumn{2}{c}{AR training (h)}
  & \multicolumn{2}{c}{AR Eval (h, 10 seeds)} \\
\cmidrule(lr){2-4}
\cmidrule(lr){5-6}
\cmidrule(lr){7-8}
& \(k{=}0\) & \(k{=}1\) & \(k{=}2\)
& \(k{=}1\) & \(k{=}2\)
& \(k{=}1\) & \(k{=}2\) \\
\midrule
Texas          &  0.7  &  0.4  &  0.3  &  0.4  &  0.3  &  0.8  &  0.6 \\
Cornell        &  0.7  &  0.8  &  0.6  &  0.1  &  1.0  &  0.8  &  0.6 \\
Wisconsin      &  0.4  &  0.8  &  0.6  &  1.0  &  0.6  &  0.8  &  0.6 \\
Chameleon      & 18.9  &  0.1  &  1.0  &  8.8  &  2.6  &  0.9  &  1.5 \\
Coauthor CS    & 23.2  &  1.0  &  1.0  &  2.0  &  2.1  &  1.0  &  0.9 \\
Coauthor Phys. & 29.8  &  2.4  &  0.4  &  7.3  &  8.3  &  1.3  &  1.8 \\
Amazon Photo   & 33.0  &  2.5  &  0.7  &  8.2  &  9.0  &  1.0  &  2.3 \\
Amazon Comp.   & 38.3  &  3.6  &  1.2  &  8.3  &  9.4  &  1.3  &  3.9 \\
Contact-HS     &  0.5  &  0.2  &  0.1  &  0.2  &  0.1  &  0.3  &  0.2 \\
Cora-CA        & 25.0  &  1.5  &  0.5  & 10.0  & 10.0  &  1.5  &  3.0 \\
\bottomrule
\end{tabular}%
}
\end{table}

\subsection{Component Ablations}\label{app:ablations}
Each variant removes one component and keeps all other settings of Table~\ref{tab:train} fixed. \emph{w/o Boundary} uses the identity embedding $\mathbf E^{\mathrm{tok}}[s_t]$ in place of $\widetilde{\mathbf E}^{\mathrm{tok}}[s_t]$
in Eq.~\eqref{eq:token}; \emph{w/o Orientation} drops $\mathbf E^{\mathrm{ori}}[o_t]$; \emph{Ordinary walks} replaces the transition law $q^{\mathrm{mv}}$ in
Eq.~\eqref{eq:mv} by an ordinary random walk over simplices that uses standard graph adjacency. Results are averaged over seeds 42--51.
\begin{table}[ht]
\centering
\caption{Component ablations. Link prediction reports test AUC; node
classification reports test macro-F1 with a linear probe. Best per row in
\best{orange}.}
\label{tab:ablations}
\small
\setlength{\tabcolsep}{4pt}
\begin{tabular}{lcccc}
\toprule
Dataset & w/o Boundary & w/o Orientation & Ordinary walks & SLM \\
\midrule
\multicolumn{5}{l}{\textit{Link prediction (AUC)}}\\
Texas            & \res{0.7350}{0.0504} & \res{0.7084}{0.0363} & \res{0.6956}{0.0429} & \best{\res{0.8288}{0.0552}} \\
Cornell          & \res{0.6237}{0.0494} & \res{0.7239}{0.0216} & \res{0.6882}{0.0304} & \best{\res{0.7742}{0.0363}} \\
Wisconsin        & \res{0.7151}{0.0416} & \res{0.7638}{0.0463} & \res{0.7718}{0.0552} & \best{\res{0.8418}{0.0486}} \\
Chameleon        & \res{0.9744}{0.0019} & \res{0.9738}{0.0019} & \res{0.9791}{0.0013} & \best{\res{0.9822}{0.0011}} \\
Amazon Photo     & \res{0.9859}{0.0006} & \res{0.9850}{0.0005} & \best{\res{0.9863}{0.0004}} & \res{0.9823}{0.0004} \\
Amazon Computers & \res{0.9819}{0.0004} & \res{0.9823}{0.0003} & \best{\res{0.9824}{0.0003}} & \res{0.9770}{0.0004} \\
Coauthor CS      & \res{0.9495}{0.0007} & \best{\res{0.9530}{0.0007}} & \res{0.9509}{0.0006} & \res{0.9502}{0.0008} \\
Coauthor Physics & \res{0.9727}{0.0002} & \best{\res{0.9728}{0.0002}} & \res{0.9704}{0.0002} & \res{0.9661}{0.0003} \\
Cora-CA          & \res{0.9898}{0.0003} & \best{\res{0.9924}{0.0003}} & \res{0.9880}{0.0002} & \res{0.9914}{0.0002} \\
Contact-HS       & \res{0.8465}{0.0087} & \res{0.8876}{0.0053} & \best{\res{0.8962}{0.0041}} & \res{0.8891}{0.0059} \\
\midrule
\multicolumn{5}{l}{\textit{Node classification (macro-F1)}}\\
Texas            & \res{0.2073}{0.0587} & \res{0.2140}{0.0422} & \res{0.2251}{0.0662} & \best{\res{0.2334}{0.0597}} \\
Cornell          & \res{0.2115}{0.0597} & \res{0.1730}{0.0427} & \res{0.1948}{0.0542} & \best{\res{0.2286}{0.0345}} \\
Wisconsin        & \res{0.2589}{0.0597} & \best{\res{0.2777}{0.0810}} & \res{0.2598}{0.0625} & \res{0.2565}{0.0714} \\
Chameleon        & \res{0.4268}{0.0264} & \res{0.4225}{0.0227} & \res{0.4331}{0.0255} & \best{\res{0.4955}{0.0181}} \\
Amazon Photo     & \res{0.8491}{0.0108} & \res{0.8538}{0.0084} & \res{0.8451}{0.0111} & \best{\res{0.8958}{0.0101}} \\
Amazon Computers & \res{0.8039}{0.0086} & \res{0.8014}{0.0128} & \res{0.8092}{0.0062} & \best{\res{0.8745}{0.0101}} \\
Coauthor CS      & \res{0.7718}{0.0120} & \res{0.7653}{0.0082} & \res{0.7558}{0.0108} & \best{\res{0.8243}{0.0060}} \\
Coauthor Physics & \res{0.8552}{0.0038} & \best{\res{0.8556}{0.0034}} & \res{0.8544}{0.0051} & \res{0.8511}{0.0089} \\
Cora-CA          & \res{0.5502}{0.0265} & \res{0.5268}{0.0275} & \best{\res{0.5545}{0.0213}} & \res{0.5465}{0.0195} \\
\bottomrule
\end{tabular}
\end{table}
\subsection{Empirical Upper-Incidence Prediction Gap}
\label{app:upper-incidence-gap}
For each level \(k\), we use the corresponding training complex. The state space \(\mathcal S_k=K_k\times\{-1,+1\}\) contains both orientations of each simplex, so \(|\mathcal S_k|=2n_k\). Let \(C_M(s,j)\) count training transitions from \(s\) to \(j\) under model \(M\). With additive smoothing \(\alpha=10^{-3}\), we define
\[
\widehat q_M(j\mid s)
=
\frac{C_M(s,j)+\alpha}
     {\sum_{\ell\in\mathcal S_k} C_M(s,\ell)+\alpha|\mathcal S_k|}.
\]
Both predictors are evaluated on the same held-out transitions sampled from the full walk:
\[
\mathrm{NLL}(M)
=
-\frac{1}{m}
\sum_{i=1}^{m}
\log \widehat q_M(j_i^\ast\mid s_i^\ast),
\]
where $(s_i^\ast, j_i^\ast)\in\mathcal S_k\times\mathcal S_k$ are the held-out transition pairs.
We define the upper-incidence prediction gap as $
\Delta_{\mathrm{up}}
=
\mathrm{NLL}_\mathrm{mod}
-
\mathrm{NLL}_\mathrm{full}.
$ A positive value means that access to upper incidence improves prediction of the full walk. Table~\ref{tab:upper-incidence-gap} reports the diagnostic for all datasets and both levels. The gap is positive in all \(20\) cases. Many transition pairs in the larger datasets are unseen during training, so finite sampling may affect the estimated gap. We use seed 42. Training uses \(200{,}000\) transitions per model, and evaluation uses \(50{,}000\) held-out transitions from the full walk.

\begin{table}[ht]
\centering
\small
\caption{%
Upper-incidence prediction-gap diagnostic. Counts \(n_k\) and \(n_{k+1}\) refer to the training complex for each row.
}
\label{tab:upper-incidence-gap}
\setlength{\tabcolsep}{4pt}
\resizebox{0.68\textwidth}{!}{%
\begin{tabular}{llrrrrr}
\toprule
Dataset & \(k\) & \(n_k\) & \(n_{k+1}\) &
\(\mathrm{NLL}_{\mathrm{full}}\) &
\(\mathrm{NLL}_{\mathrm{mod}}\) &
\(\Delta_{\mathrm{up}}\uparrow\) \\
\midrule
\multicolumn{7}{l}{\itshape Well-sampled} \\[1pt]
Texas        & 1 &        279 &         58 & 3.478 & 4.634 & \textbf{1.156} \\
Texas        & 2 &         67 &          7 & 1.510 & 4.500 & \textbf{2.990} \\
Cornell      & 1 &        277 &         52 & 3.239 & 4.277 & \textbf{1.038} \\
Cornell      & 2 &         59 &          5 & 1.157 & 3.446 & \textbf{2.289} \\
Wisconsin    & 1 &        450 &        102 & 3.504 & 4.607 & \textbf{1.103} \\
Wisconsin    & 2 &        118 &         12 & 1.366 & 4.247 & \textbf{2.881} \\
\midrule
\multicolumn{7}{l}{\itshape Under-sampled} \\[1pt]
Coauthor CS    & 2 &   85\,799 &    60\,401 & 10.375 & 11.596 & \textbf{1.221} \\
Coauthor Phys. & 2 &  468\,550 &   484\,759 & 13.434 & 13.701 & \textbf{0.268} \\
Chameleon      & 2 &  343\,066 & 4\,105\,042 & 13.243 & 13.428 & \textbf{0.184} \\
Coauthor CS    & 1 &   81\,894 &    72\,931 & 11.613 & 11.782 & \textbf{0.169} \\
Chameleon      & 1 &   31\,371 &   291\,607 & 10.802 & 10.903 & \textbf{0.102} \\
Amazon Photo   & 2 &  717\,400 & 2\,830\,548 & 14.079 & 14.171 & \textbf{0.092} \\
Amazon Comp.   & 2 &1\,527\,469& 5\,690\,930 & 14.888 & 14.930 & \textbf{0.041} \\
Amazon Photo   & 1 &  119\,081 &   609\,790 & 12.309 & 12.344 & \textbf{0.035} \\
Coauthor Phys. & 1 &  247\,962 &   398\,268 & 13.031 & 13.063 & \textbf{0.031} \\
Amazon Comp.   & 1 &  245\,861 & 1\,298\,350 & 13.074 & 13.089 & \textbf{0.014} \\
\midrule
\multicolumn{7}{l}{\itshape Higher-order} \\[1pt]
Cora-CA      & 1 &     14{,}942 &     70{,}105 & 9.499 & 9.661 & \textbf{0.162} \\
Cora-CA      & 2 &     82{,}475 &    376{,}331 & 10.638 & 11.915 & \textbf{1.277} \\
Contact-HS   & 1 &      5{,}818 &      2{,}015 & 7.641 & 8.990 & \textbf{1.348} \\
Contact-HS   & 2 &      2{,}370 &        204 & 2.468 & 4.676 & \textbf{2.208} \\
\bottomrule
\end{tabular}%
}
\end{table}
\subsection{Autoregressive Evaluation AUC}
\label{app:ar-eval}
Table~\ref{tab:ar-auc2} further demonstrates the overall advantage of SLM over the GRU and standard Transformer baselines, with SLM achieving the highest AUC in 15 of the 20 dataset--dimension comparisons.


\begin{table*}[ht]
\centering
\small
\caption{%
  AR next-simplex prediction AUC.
  Ten-seed mean~$\pm$~std (seeds 42--51), context length $c=32$,
  50 negatives per query (75\% frequent).}
\label{tab:ar-auc2}
\resizebox{0.9\textwidth}{!}{%
\begin{tabular}{l ccc ccc}
\toprule
& \multicolumn{3}{c}{$k=1$ edge-level walks}
& \multicolumn{3}{c}{$k=2$ triangle-level walks} \\
\cmidrule(lr){2-4}
\cmidrule(lr){5-7}
Dataset
& GRU & Standard Transformer & \textbf{SLM}
& GRU & Standard Transformer & \textbf{SLM} \\
\midrule

Texas
& \res{0.8378}{0.0033}
& \res{0.8415}{0.0046}
& \best{\res{0.8418}{0.0050}}
& \best{\res{0.8487}{0.0122}}
& \res{0.8464}{0.0119}
& \res{0.8476}{0.0105} \\

Cornell
& \res{0.8419}{0.0106}
& \res{0.8406}{0.0108}
& \best{\res{0.8429}{0.0123}}
& \res{0.8603}{0.0062}
& \res{0.8626}{0.0073}
& \best{\res{0.8638}{0.0095}} \\

Wisconsin
& \res{0.8349}{0.0054}
& \best{\res{0.8432}{0.0039}}
& \res{0.8405}{0.0055}
& \res{0.8547}{0.0079}
& \res{0.8558}{0.0049}
& \best{\res{0.8568}{0.0071}} \\

Chameleon
& \res{0.8462}{0.0040}
& \best{\res{0.9195}{0.0046}}
& \res{0.8397}{0.0051}
& \res{0.6998}{0.0043}
& \res{0.6896}{0.0047}
& \best{\res{0.8742}{0.0044}} \\

Amazon Photo
& \res{0.8325}{0.0038}
& \res{0.8571}{0.0042}
& \best{\res{0.8992}{0.0036}}
& \res{0.8075}{0.0069}
& \res{0.6636}{0.0045}
& \best{\res{0.8762}{0.0082}} \\

Amazon Computers
& \res{0.8652}{0.0024}
& \res{0.8622}{0.0065}
& \best{\res{0.8789}{0.0047}}
& \res{0.6010}{0.0041}
& \res{0.5628}{0.0077}
& \best{\res{0.8726}{0.0043}} \\

Coauthor CS
& \res{0.8724}{0.0058}
& \best{\res{0.8763}{0.0043}}
& \res{0.8753}{0.0058}
& \res{0.8595}{0.0052}
& \res{0.8691}{0.0049}
& \best{\res{0.8704}{0.0050}} \\

Coauthor Physics
& \res{0.8258}{0.0052}
& \best{\res{0.8838}{0.0048}}
& \res{0.8823}{0.0042}
& \res{0.8416}{0.0062}
& \res{0.8522}{0.0060}
& \best{\res{0.8717}{0.0060}} \\

Cora-CA
& \res{0.8710}{0.0053}
& \res{0.8735}{0.0060}
& \best{\res{0.8804}{0.0057}}
& \res{0.8671}{0.0037}
& \res{0.8724}{0.0045}
& \best{\res{0.8736}{0.0041}} \\

Contact-HS
& \res{0.8067}{0.0063}
& \res{0.8455}{0.0078}
& \best{\res{0.8626}{0.0039}}
& \res{0.8682}{0.0071}
& \res{0.8737}{0.0098}
& \best{\res{0.8747}{0.0077}} \\

\bottomrule
\end{tabular}%
}
\end{table*}


\end{document}